\pdfoutput=1
\documentclass[letterpaper, 10 pt, journal, twoside]{IEEEtran}

\usepackage{cite}
\usepackage{amsmath,amssymb}
\usepackage{graphicx}
\usepackage{booktabs}
\usepackage{url}
\usepackage[hidelinks]{hyperref}
\hypersetup{pdftitle={LEVEL: Calibrating the LiDAR Elevation Offset to Suppress Vertical Drift in LiDAR Odometry}, pdfauthor={Lingtong Zhong}}

\newcommand{\dgr}{^\circ}
\newcommand{\dpk}{$\dgr$/km}
\newcommand{\dsens}{\delta_\mathrm{s}}
\newcommand{\dhost}{\delta_\mathrm{h}}
\newcommand{\dzero}{\delta^\star}
\newcommand{\dtrue}{\delta_0}
\newcommand{\kitKissAteNone}{4.02}
\newcommand{\kitKissAteHost}{1.80}

\newcommand{\kitKissRrelNone}{0.455}
\newcommand{\kitKissRrelHost}{0.146}

\newcommand{\kitKissZNone}{3.54}
\newcommand{\kitKissZHost}{0.98}
\newcommand{\kitKissZSens}{0.75}

\newcommand{\kitKissTiltNone}{5.31}
\newcommand{\kitKissTiltHost}{0.21}

\newcommand{\kitKissTiltPool}{0.28}

\newcommand{\kitKissTrelNone}{1.07}
\newcommand{\kitKissTrelHost}{0.50}

\newcommand{\kitKissSignedSens}{$-$0.76}
\newcommand{\odyKissAteNone}{49.0}
\newcommand{\odyKissAteHost}{19.7}

\newcommand{\odyKissWinsAte}{25}
\newcommand{\odyKissZNone}{29.2}
\newcommand{\odyKissZHost}{3.21}

\newcommand{\odyKissWinsZ}{25}
\newcommand{\odyKissTiltNone}{3.10}
\newcommand{\odyKissTiltHost}{0.26}

\newcommand{\odyKissWinsTilt}{26}
\newcommand{\odyKissSegNone}{3.9}
\newcommand{\odyKissSegHost}{3.7}

\newcommand{\shareKissOdysseyZ}{95}

\newcommand{\ownKissTiltNone}{2.66}

\newcommand{\sixKissTiltSens}{0.61}
\newcommand{\ownKissTiltHost}{0.24}

\newcommand{\kitGenzAteNone}{3.82}
\newcommand{\kitGenzAteHost}{1.45}

\newcommand{\kitGenzRrelNone}{0.442}
\newcommand{\kitGenzRrelHost}{0.119}

\newcommand{\kitGenzZNone}{3.45}
\newcommand{\kitGenzZHost}{0.77}
\newcommand{\kitGenzZSens}{0.55}

\newcommand{\kitGenzTiltNone}{5.39}
\newcommand{\kitGenzTiltHost}{0.27}

\newcommand{\kitGenzTiltPool}{0.26}

\newcommand{\kitGenzTrelNone}{1.07}
\newcommand{\kitGenzTrelHost}{0.52}

\newcommand{\kitGenzSignedSens}{$-$0.94}
\newcommand{\odyGenzAteNone}{71.7}
\newcommand{\odyGenzAteHost}{29.1}

\newcommand{\odyGenzWinsAte}{25}
\newcommand{\odyGenzZNone}{33.2}
\newcommand{\odyGenzZHost}{2.33}

\newcommand{\odyGenzWinsZ}{25}
\newcommand{\odyGenzTiltNone}{3.33}
\newcommand{\odyGenzTiltHost}{0.38}

\newcommand{\odyGenzWinsTilt}{25}

\newcommand{\shareGenzOdysseyZ}{85}

\newcommand{\ownGenzTiltNone}{2.69}

\newcommand{\sixGenzTiltSens}{0.53}
\newcommand{\ownGenzTiltHost}{0.08}

\newcommand{\ownRngTiltNoneMin}{2.5}
\newcommand{\ownRngTiltNoneMax}{2.8}
\newcommand{\ownRngTiltSensMin}{0.5}
\newcommand{\ownRngTiltSensMax}{0.7}

\newcommand{\ownRngZNoneMin}{29}
\newcommand{\ownRngZNoneMax}{64}
\newcommand{\ownRngZSensMin}{5.4}
\newcommand{\ownRngZSensMax}{19.9}
\newcommand{\ownRngZHostMin}{3.0}
\newcommand{\ownRngZHostMax}{4.2}

\newcommand{\ownSignedHostMin}{$-$0.32}
\newcommand{\ownSignedHostMax}{$+$0.04}
\newcommand{\ownCovMin}{87}
\newcommand{\ownCovMax}{90}
\newcommand{\ownKmOut}{4.8}
\newcommand{\ownKmB}{8.1}
\newcommand{\ownKmC}{7.4}
\newcommand{\kapKissKit}{24.3 to 27.5}

\newcommand{\zsdKissKit}{0.012}

\newcommand{\kapGenzKit}{24.8 to 30.0}

\newcommand{\zsdGenzKit}{0.012}

\newcommand{\kapKissOdy}{22.8 to 33.7}

\newcommand{\zsdKissOdy}{0.011}
\newcommand{\zrangeKissOdy}{0.113$\dgr$ to 0.148$\dgr$}
\newcommand{\kapGenzOdy}{25.2 to 35.1}

\newcommand{\zsdGenzOdy}{0.012}
\newcommand{\zrangeGenzOdy}{0.108$\dgr$ to 0.144$\dgr$}
\newcommand{\looKissKitMin}{0.21}
\newcommand{\looKissKitMed}{0.24}
\newcommand{\looKissKitMax}{0.79}
\newcommand{\looKissKitCal}{0.21}

\newcommand{\looKissOdyMin}{0.21}
\newcommand{\looKissOdyMed}{0.26}
\newcommand{\looKissOdyMax}{0.58}
\newcommand{\looKissOdyCal}{0.21}

\newcommand{\looGenzOdyMax}{0.64}

\newcommand{\batchKissSecondTilt}{0.29}
\newcommand{\batchKissSecondZNone}{20.8}
\newcommand{\batchKissSecondZHost}{2.44}

\newcommand{\batchGenzSecondTilt}{0.43}
\newcommand{\batchGenzSecondZNone}{24.1}
\newcommand{\batchGenzSecondZHost}{1.67}
\newcommand{\odyNall}{29}
\newcommand{\odyAllOtherChange}{12}
\newcommand{\odyAllKissTiltNone}{4.11}
\newcommand{\odyAllKissTiltHost}{1.24}

\newcommand{\pgKissTiltNone}{$+$10.9 to $+$15.2}
\newcommand{\pgKissTiltHost}{$+$8.8 to $+$11.5}
\newcommand{\pgKissShift}{$-$3.1}
\newcommand{\pgKissPred}{$-$3.2}
\newcommand{\pgKissZero}{0.43}
\newcommand{\odyAllGenzTiltNone}{4.21}
\newcommand{\odyAllGenzTiltHost}{1.21}

\newcommand{\pgGenzTiltNone}{$+$10.4 to $+$13.8}
\newcommand{\pgGenzTiltHost}{$+$7.0 to $+$10.5}
\newcommand{\pgGenzShift}{$-$3.5}
\newcommand{\pgGenzPred}{$-$3.5}

\newcommand{\hKissHwyNone}{46 to 51}
\newcommand{\hKissHwyHost}{63 to 81}
\newcommand{\hKissHtNone}{274 to 354}
\newcommand{\hKissHtHost}{60 to 68}

\newcommand{\coneOdyMin}{0.063}
\newcommand{\coneOdyMax}{0.114}
\newcommand{\coneOdyMinSeq}{CountryRoad1}
\newcommand{\coneOdyMaxSeq}{UndergroundCarPark1}
\newcommand{\coneOdyN}{9}
\newcommand{\coneOdyRank}{third largest}
\newcommand{\conePgValid}{106}
\newcommand{\conePredKissMin}{1.65}
\newcommand{\conePredKissPool}{0.82}

\newcommand{\conePredGenzMin}{1.67}
\newcommand{\conePredGenzPool}{0.76}

\newcommand{\conePoolDelta}{0.0957}
\newcommand{\conePoolSe}{0.0029}
\newcommand{\conePoolValid}{7141}
\newcommand{\conePoolNear}{0.100}
\newcommand{\conePoolFar}{0.092}
\newcommand{\conePoolRing}{0.011}

\newcommand{\kapMadKit}{34.8}

\newcommand{\kapMadOdy}{28.7}

\newcommand{\allMadTiltNone}{3.09}
\newcommand{\allMadTiltHost}{0.70}

\newcommand{\allMadWinsZ}{8}
\newcommand{\allMadWinsAcc}{9}

\newcommand{\allAloamTiltHost}{0.78}

\newcommand{\allAloamWinsZ}{8}
\newcommand{\allAloamWinsAcc}{9}

\newcommand{\allLegoTiltHost}{0.94}

\newcommand{\allLegoWinsZ}{9}
\newcommand{\allLegoWinsAcc}{9}

\newcommand{\allRoloTiltHost}{0.40}

\newcommand{\allRoloWinsZ}{10}
\newcommand{\allRoloWinsAcc}{10}

\newcommand{\kitLoopZHostMin}{0.9}
\newcommand{\kitLoopZHostMax}{2.5}
\newcommand{\odyShortZMax}{0.31}
\newcommand{\sqMadKitOneZNone}{17.5}

\newcommand{\sqMadKitOneZHost}{8.64}
\newcommand{\sqMadKitOneTiltHost}{2.1}
\newcommand{\sqAloamKitOneZNone}{18.7}

\newcommand{\sqAloamKitOneZHost}{8.26}
\newcommand{\sqAloamKitOneTiltHost}{2.1}
\newcommand{\sqLegoKitOneZNone}{28.4}

\newcommand{\sqLegoKitOneZHost}{15.1}

\newcommand{\sqRoloKitOneZNone}{19.4}

\newcommand{\sqRoloKitOneZHost}{1.83}

\newcommand{\ownGenzHostAbsMax}{0.12}
\newcommand{\ownZeroKissB}{0.129}
\newcommand{\ownZeroKissC}{0.119}
\newcommand{\ownZeroDiffKissMax}{0.016}

\newcommand{\zeroDiffKissKit}{0.028}
\newcommand{\zeroDiffKissOdy}{0.022}
\newcommand{\ownGenzStepC}{2.7}
\newcommand{\ownGenzRateCNoStep}{$-$0.67}
\newcommand{\ownKissTiltHostOut}{$-$0.47}
\newcommand{\ownGenzTiltHostOut}{$-$0.06}
\newcommand{\ownKissAccRatioB}{8.1}
\newcommand{\ownKissAccRatioC}{7.3}
\newcommand{\ownGenzAccRatioB}{12.8}
\newcommand{\ownGenzAccRatioC}{10.4}
\newcommand{\hostlawKappaMin}{27}
\newcommand{\hostlawKappaMax}{48}
\newcommand{\hostlawZeroMin}{0.09}
\newcommand{\hostlawZeroMax}{0.20}

\newcommand{\cmpDeltaMin}{0.088}
\newcommand{\cmpDeltaMax}{0.163}

\newcommand{\cmpTiltNoneMin}{3.09}
\newcommand{\cmpTiltNoneMax}{6.30}

\newcommand{\zeroCorr}{0.95}
\newcommand{\zeroCorrOdy}{0.06}

\newcommand{\kitKm}{22.2}
\newcommand{\odyKm}{158}
\newcommand{\odyN}{33}
\newcommand{\odyNtest}{26}
\newcommand{\odyNnew}{20}

\newcommand{\borSens}{0.0426}

\newcommand{\borSensSe}{0.0050}
\newcommand{\borSensValid}{1266}

\newcommand{\borNear}{0.020}
\newcommand{\borFar}{0.051}
\newcommand{\borRing}{0.031}

\newcommand{\borHeight}{2.10}
\newcommand{\borKissHost}{0.0667}

\newcommand{\borKissSecant}{17.4}
\newcommand{\borKissZero}{0.0697}

\newcommand{\borKissTestTiltNone}{$+$1.21}

\newcommand{\borKissTestZNone}{18.1}
\newcommand{\borKissTestAteNone}{65.6}

\newcommand{\borKissTestTiltSens}{$+$0.42}

\newcommand{\borKissTestZSens}{7.52}

\newcommand{\borKissTestTiltHost}{$-$0.03}

\newcommand{\borKissTestZHost}{2.71}
\newcommand{\borKissTestAteHost}{62.7}

\newcommand{\borKissTestZRatio}{6.7}
\newcommand{\borGenzHost}{0.0641}

\newcommand{\borGenzSecant}{17.0}
\newcommand{\borGenzZero}{0.0671}

\newcommand{\borGenzTestTiltNone}{$+$1.07}

\newcommand{\borGenzTestZNone}{13.8}
\newcommand{\borGenzTestAteNone}{78.4}

\newcommand{\borGenzTestTiltSens}{$+$0.29}

\newcommand{\borGenzTestZSens}{4.39}

\newcommand{\borGenzTestTiltHost}{$-$0.11}

\newcommand{\borGenzTestZHost}{4.54}
\newcommand{\borGenzTestAteHost}{71.9}

\newcommand{\borGenzTestZRatio}{3.0}
\newcommand{\borKmCal}{9.5}
\newcommand{\borKmTest}{11.1}
\newcommand{\borShareKiss}{69}

\newcommand{\borKissTestZero}{0.0650}
\newcommand{\borGenzTestZero}{0.0584}
\newcommand{\borWinLo}{7.5}
\newcommand{\borWinHi}{22.5}
\newcommand{\borLasersFive}{7}
\newcommand{\borWinLasers}{20}
\newcommand{\borTestSens}{0.0390}
\newcommand{\borTestSensSe}{0.0047}
\newcommand{\borTestWinLo}{8.0}
\newcommand{\borTestWinHi}{24.0}

\newcommand{\borFixSens}{-0.0865}

\newcommand{\borFixKissHost}{0.0525}
\newcommand{\borFixKissZero}{0.0695}
\newcommand{\borFixKissTestTiltSens}{$+$2.83}
\newcommand{\borFixKissTestZSens}{37.3}

\newcommand{\borFixGenzHost}{0.0498}
\newcommand{\borFixGenzZero}{0.0663}

\newcommand{\accKissHtPeakNone}{3720}

\newcommand{\accKissHtPeakHost}{211}

\newcommand{\accKissKitOnePeakNone}{213}

\newcommand{\accKissKitOnePeakHost}{19}

\newcommand{\accKissSuburbPeakNone}{401}

\newcommand{\accKissSuburbPeakHost}{5.1}

\newcommand{\accKissCountryPeakNone}{288}

\newcommand{\accKissCountryPeakHost}{13}

\newcommand{\accKissHighwayPeakNone}{1518}

\newcommand{\accKissHighwayPeakHost}{191}

\newcommand{\accKissBorRmsNone}{154}

\newcommand{\accKissBorRmsSens}{62.3}

\newcommand{\accKissBorRmsHost}{13.2}

\newcommand{\accGenzHtPeakNone}{3785}

\newcommand{\accGenzHtPeakHost}{407}

\newcommand{\accGenzKitOnePeakNone}{216}

\newcommand{\accGenzKitOnePeakHost}{15}

\newcommand{\accGenzSuburbPeakNone}{428}

\newcommand{\accGenzSuburbPeakHost}{4.2}

\newcommand{\accGenzCountryPeakNone}{326}

\newcommand{\accGenzCountryPeakHost}{22}

\newcommand{\accGenzHighwayPeakNone}{1863}

\newcommand{\accGenzHighwayPeakHost}{49}

\newcommand{\accGenzBorRmsNone}{131}

\newcommand{\accGenzBorRmsSens}{42.4}

\newcommand{\accGenzBorRmsHost}{7.07}

\newcommand{\ownAccPeakNoneMin}{862}
\newcommand{\ownAccPeakNoneMax}{1095}
\newcommand{\ownAccPeakSensMin}{149}
\newcommand{\ownAccPeakSensMax}{236}
\newcommand{\ownAccPeakHostMin}{65}
\newcommand{\ownAccPeakHostMax}{129}
\newcommand{\accKissKitMeanNone}{19.3}
\newcommand{\accKissKitMeanSens}{2.42}
\newcommand{\accKissKitMeanHost}{2.80}

\newcommand{\accKissOdyMeanNone}{326}
\newcommand{\accKissOdyMeanHost}{25.7}
\newcommand{\accKissOdyRatio}{12.7}

\newcommand{\ownKissAccNone}{437}

\newcommand{\ownKissAccHost}{55.5}
\newcommand{\accRoloKitOneNone}{111}
\newcommand{\accRoloKitOneHost}{2.28}

\newcommand{\accMadKitOneHost}{40.8}

\newcommand{\accAloamKitOneHost}{40.9}

\newcommand{\accLegoKitOneHost}{37.5}
\newcommand{\accGenzKitMeanNone}{18.9}
\newcommand{\accGenzKitMeanSens}{2.83}
\newcommand{\accGenzKitMeanHost}{1.97}

\newcommand{\accGenzOdyMeanNone}{365}
\newcommand{\accGenzOdyMeanHost}{22.5}
\newcommand{\accGenzOdyRatio}{16.3}

\newcommand{\ownGenzAccNone}{429}

\newcommand{\ownGenzAccHost}{35.8}
\newcommand{\pgAccThreeKissNone}{0.36}
\newcommand{\pgAccThreeKissHost}{0.51}
\newcommand{\pgAccThreeGenzNone}{0.21}
\newcommand{\pgAccThreeGenzHost}{0.39}
\newcommand{\pgAccMax}{0.5}

\newcommand{\accGenzMoreMax}{23}
\newcommand{\odyTilt}{0.32}

\newcommand{\coneKitNear}{0.186}
\newcommand{\coneKitFar}{0.259}
\newcommand{\coneKitRing}{0.064}
\newcommand{\coneKitPoolNear}{0.157}
\newcommand{\coneKitPoolFar}{0.223}
\newcommand{\coneKitGap}{0.073}
\newcommand{\coneKitPoolGap}{0.067}
\newcommand{\coneKitSyst}{0.05}
\newcommand{\coneKitStill}{0.0003}
\newcommand{\coneKitPoolStill}{0.0011}
\newcommand{\stepDiffMax}{0.0005}
\newcommand{\stepDiffBor}{0.003}
\newcommand{\zeroCorrOdyN}{9}
\newcommand{\batchLongKissFirst}{0.17}
\newcommand{\batchLongKissSecond}{0.17}
\newcommand{\batchLongGenzFirst}{0.23}
\newcommand{\batchLongGenzSecond}{0.24}
\newcommand{\madFiveTiltNone}{$+$2.96}
\newcommand{\madFiveTiltTwo}{$-$4.00}
\newcommand{\madRefPred}{3.66}
\newcommand{\hostlawDevMax}{0.4}
\newcommand{\ateAloamKitTwoNone}{118}
\newcommand{\ateAloamRestNone}{3.36}
\newcommand{\ateAloamKitTwoHost}{117}
\newcommand{\ateAloamRestHost}{2.10}
\newcommand{\ateLegoKitOneNone}{254}
\newcommand{\ateLegoRestNone}{8.47}
\newcommand{\ateLegoKitOneHost}{243}
\newcommand{\ateLegoRestHost}{7.67}

\newcommand{\fitcol}[1]{\resizebox{\ifdim\width>\columnwidth\columnwidth\else\width\fi}{!}{#1}}
\newcommand{\fittext}[1]{\resizebox{\ifdim\width>\textwidth\textwidth\else\width\fi}{!}{#1}}

\begin{document}

\title{LEVEL: Calibrating the LiDAR Elevation Offset to Suppress Vertical Drift in LiDAR Odometry}

\author{Lingtong Zhong%
\thanks{L.~Zhong is with Southeast University, Nanjing, China (e-mail: {\tt\footnotesize 230228946@seu.edu.cn}).}%
}

\markboth{Preprint}{Zhong: LEVEL: Calibrating the LiDAR Elevation Offset}

\maketitle

\begin{abstract}
Vertical drift, the growth of pitch and height errors with travelled distance, is a well-known weakness of LiDAR odometry on road vehicles.
Several open-source pipelines rotate the KITTI beams upward by a hard-coded $0.205\dgr$, but how this intrinsic calibration constant is obtained, how it affects the odometry and whether other sensors require one have not been explained.
For spinning multi-beam LiDARs, we show that it compensates an effective elevation offset common to all beams.
An offset of $0.05\dgr$ to $0.2\dgr$ bends flat ground into a shallow cone in every scan, which scan-to-map registration converts into a pitch drift of 17 to 35\,\dpk{} per degree of offset.
We present LEVEL, a plug-in that removes the offset from the input of an unmodified odometry and determines it at two levels: a sensor value, estimated from the ground cone without poses, inertial data or ground truth, together with tests that detect when it cannot be estimated or is unreliable, and a host value, which refines the sensor value for a given odometry with two runs on one reference sequence.
With one calibration sequence per sensor, the host values of KISS-ICP and GenZ-ICP recover the KITTI constant to within $0.006\dgr$ and reduce the mean pitch drift from more than 3\,\dpk{} to less than 0.4\,\dpk, on KITTI as well as on \odyNtest{} test sequences of the Odyssey dataset (128-beam Ouster), for which no correction had been published.
On Odyssey, the height error accumulated from the start of the route falls by factors of \accKissOdyRatio{} and \accGenzOdyRatio.
The correction is also effective on the 128-beam Velodyne of Boreas-RT, and four further scan-to-map pipelines follow the same drift law on KITTI.
The route dependence of the drift-free value, about $0.01\dgr$, bounds the accuracy of a constant correction.
\end{abstract}


\section{Introduction}

\IEEEPARstart{L}{iDAR} odometry (LO) estimates ego-motion by registering each scan to a local map built from earlier scans \cite{zhang2014loam,deschaud2018imls,dellenbach2022ct,vizzo2023kiss,lee2025genz,zheng2024trajlo,ferrari2024mad}.
On road vehicles its error is anisotropic.
Buildings and vegetation constrain the horizontal motion well, whereas height and pitch rest mostly on the road surface, which is observed at grazing angles.
Vertical drift is therefore a well-known weakness of LO.
It is usually mitigated downstream, by ground constraints \cite{shan2018lego,koide2019portable,wei2021groundslam} or by fusing an inertial measurement unit (IMU) \cite{shan2020liosam,xu2022fastlio2}.

\begin{figure}[t]
\centering
\includegraphics[width=\columnwidth]{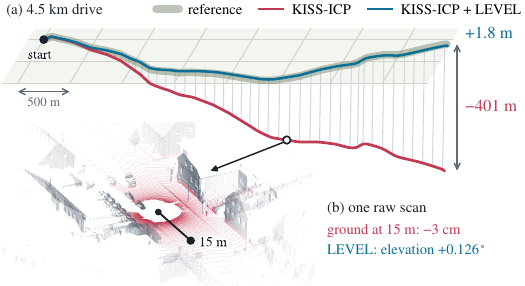}
\caption{Trajectory of the 4.5\,km Suburb1 drive (Odyssey dataset) estimated by KISS-ICP without and with LEVEL, compared with the reference. (a) Oblique view over a 500\,m ground grid, heights exaggerated three times. Both estimates start at the first reference pose and are not aligned afterwards; the numbers give the height error at the end. (b) One of the raw scans. In the median over the drive, the ground at 15\,m appears only about 3\,cm too low. LEVEL corrects the elevation by a constant $0.126\dgr$, calibrated on a different sequence, and thereby reduces the largest height error from \accKissSuburbPeakNone{} to \accKissSuburbPeakHost\,m (GenZ-ICP: from \accGenzSuburbPeakNone{} to \accGenzSuburbPeakHost\,m).}
\label{fig:teaser}
\end{figure}

A widely used correction in this field has, to our knowledge, never been explained.
IMLS-SLAM \cite{deschaud2018imls} reported ``a distortion of the scan point clouds because of a bad intrinsic calibration'' of the KITTI sensor \cite{geiger2012kitti} and corrected the vertical angle of all laser beams by $0.22\dgr$.
Later work uses $0.195\dgr$ \cite{zheng2021elo} or $0.205\dgr$ \cite{dellenbach2022ct}, and the open-source implementations of KISS-ICP \cite{vizzo2023kiss}, GenZ-ICP \cite{lee2025genz} and MAD-ICP \cite{ferrari2024mad} hard-code $0.205\dgr$ in their KITTI data loaders.
The KISS-ICP source states that the function ``only applies for the KITTI dataset, and should NOT be used by any other dataset''.
The value has been passed on by citation; to our knowledge, no work explains how it is obtained, how it affects the odometry, or whether other sensors require a similar correction.

This paper answers these three questions.
First, the correction compensates an effective elevation offset common to all beams, that is, an error of the elevation-angle intrinsics or an effect equivalent to it.
Such an offset makes flat ground appear as a shallow cone in every scan, and scan-to-map registration turns the cone into a pitch error that grows linearly with the travelled distance.
Second, the effect is not specific to KITTI.
On the 128-beam Ouster of the public Odyssey dataset \cite{odyssey} the offset is about $0.10\dgr$, and leaving it uncorrected causes a pitch drift of about $3$\,\dpk{} and, on a 4.5\,km route, a height error that accumulates to more than 400\,m (Fig.~\ref{fig:teaser}); the 128-beam Velodyne of Boreas-RT \cite{lisus2026boreasrt} drifts in the same way.
Third, the offset can be calibrated like any other intrinsic parameter: for the sensor from raw scans without any reference, and for a given odometry from one sequence with a reference trajectory.

This paper considers LiDAR-only odometry with mechanically spinning multi-beam LiDARs, the sensor type of most public driving datasets.
We call the odometry that receives the corrected scans the \emph{host}.
Our contributions are:
\begin{itemize}
\item an empirical drift law: the pitch drift rate of scan-to-map odometry is linear in the elevation correction, with a gain of 17 to 35\,\dpk{} per degree for KISS-ICP and GenZ-ICP on three sensors and of the same order for four further scan-to-map pipelines (Sec.~\ref{sec:mechanism}, \ref{sec:law} and \ref{sec:others});
\item a ground-cone estimator that measures the offset of the sensor (the \emph{sensor value}) from the scans of a normal drive, one scan at a time, without poses, IMU or ground truth, with a window set by the number of lasers that reach the ground and built-in tests that detect when the offset cannot be estimated or the estimate is unreliable (Sec.~\ref{sec:cone});
\item the observation that a host is drift-free at a slightly different value (the \emph{host value}), which depends on both host and sensor, and a two-run procedure that finds it on one sequence with a reference trajectory, also from a poor starting value (Sec.~\ref{sec:host});
\item LEVEL (LiDAR elevation-offset correction for vertical levelling), a ROS module that applies the correction in front of an unmodified odometry, evaluated with KISS-ICP and GenZ-ICP on KITTI, Odyssey and Boreas-RT and with four further pipelines on KITTI, including the cases where a constant is not enough (Sec.~\ref{sec:exp}).
\end{itemize}

\section{Related Work}

\subsection{Intrinsic Calibration of Multi-Beam LiDAR}
Per-beam intrinsic parameters (elevation and azimuth angles, range offset and scale) have been calibrated against planar targets or a terrestrial-scanner reference \cite{glennie2010static,gordon2013calibration,glennie2016vlp16}, and without targets by maximising the consistency of a point cloud collected from a moving platform \cite{levinson2010unsupervised,nouira2016point} or jointly with LiDAR--IMU extrinsics \cite{lv2022oalicalib}.
These methods estimate many parameters, are evaluated by map sharpness or plane misclosure, and require dedicated data or a full trajectory; their effect on odometry drift is not quantified.
Closest to our topic, Zhang \emph{et al.}~\cite{zhang2021intrinsic} correct the eccentric optical centre of a rotating LiDAR, attribute the vertical drift of LeGO-LOAM qualitatively to ground-point distortion, and report gains of one to two percent on sequences shorter than 1\,km.
Laconte \emph{et al.}~\cite{laconte2019lidar} show that a range bias depending on the incidence angle bends maps reproducibly, and Ground-SLAM \cite{wei2021groundslam} attributes a bowl-shaped vertical drift to the same bias on the ground.
In contrast, we isolate a single intrinsic parameter, the elevation offset common to all beams, quantify its effect on odometry, and provide a target-free field calibration for it.
The principle of our estimator, observing a flat surface with a scanning lidar, is also used to level scanning wind lidars against the sea surface \cite{rott2022alignment,gramitzky2026ssl}.

\subsection{Suppressing Vertical Drift}
LeGO-LOAM \cite{shan2018lego} segments the ground and uses it to constrain height, roll and pitch, and GND-LO \cite{galeote2023gndlo} aligns ground patches before estimating the remaining motion from walls.
MULLS \cite{pan2021mulls} balances the constraints of ground, facade and pole features, and ROLO-SLAM \cite{wang2025rolo} decouples rotation from translation to limit vertical drift on uneven terrain.
Floor-plane factors \cite{koide2019portable} and ground landmarks \cite{wei2021groundslam} add ground constraints to a pose graph.
LiDAR--inertial systems \cite{shan2020liosam,xu2022fastlio2} observe roll and pitch through gravity.
These approaches constrain the estimate, whereas LEVEL removes an error source in the measurement; Sec.~\ref{sec:others} shows that LeGO-LOAM and ROLO-SLAM still drift on uncorrected scans and benefit from the correction.

\section{Elevation Offset and Vertical Drift}
\label{sec:mechanism}

\subsection{Offset Model and Correction}
Let $\mathbf{p}=(x,y,z)^\top$ be a point in the sensor frame, with $z$ along the rotation axis and pointing up, and $\rho=\sqrt{x^2+y^2}$ its horizontal range.
In a mechanically spinning multi-beam LiDAR, each laser fires at a fixed elevation angle while the head rotates about $z$, so that every laser traces a cone of constant elevation and the scan consists of rings.
The elevation angles are intrinsic parameters, stored by the manufacturer or calibrated per unit.
We model the sensor as reporting every beam at an elevation that is too low by a constant $\dtrue$.
Sensors without this ring structure, such as non-repetitive prism scanners or solid-state devices, are outside the scope of this paper.
The correction with parameter $\delta$ rotates each point by $\delta$ within its own vertical plane,
\begin{equation}
\begin{gathered}
\rho' = \rho\cos\delta - z\sin\delta, \qquad z' = z\cos\delta + \rho\sin\delta,\\
(x',\,y') = (\rho'/\rho)\,(x,\,y),
\end{gathered}
\label{eq:corr}
\end{equation}
so that the three-dimensional range and the azimuth are unchanged.
For $\delta=0.205\dgr$, \eqref{eq:corr} is identical to the KITTI correction of \cite{vizzo2023kiss,lee2025genz}.

We call $\dtrue$ an \emph{effective} offset.
The data do not tell whether the beam angles stored in the sensor are wrong by this amount or whether another effect mimics it; a range bias that grows with the incidence angle \cite{laconte2019lidar} also lowers distant ground.
What we show is that the ground in the raw scans has the shape that such an offset produces (Sec.~\ref{sec:coneres}) and that one constant in \eqref{eq:corr} removes this shape and most of the drift.

\subsection{The Ground Cone}
\begin{figure}[t]
\centering
\includegraphics[width=\columnwidth]{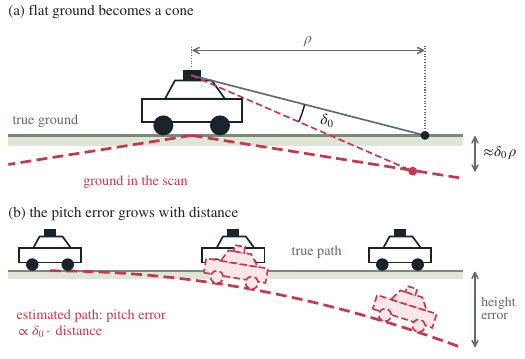}
\caption{(a) A uniform elevation offset $\dtrue$ (exaggerated) lowers a point at horizontal range $\rho$ by about $\dtrue\rho$: flat ground becomes a cone. (b) Scan-to-map registration turns the cone into a pitch error that grows linearly with distance; the estimated path sinks below the true one.}
\label{fig:geometry}
\end{figure}

Consider a sensor at height $h$ above flat ground.
A ground return at horizontal range $\rho$ has $z=-h$.
With the offset, to first order in $\dtrue$, the scan contains
\begin{equation}
\tilde z \approx -h - \dtrue\,\rho .
\label{eq:cone}
\end{equation}
Flat ground becomes a cone with its apex below the sensor (Fig.~\ref{fig:geometry}a).
For $\dtrue=0.2\dgr$ the ground is 5\,cm too low at 15\,m and 17\,cm too low at 50\,m, too little to be noticed in a single scan.

\subsection{From Cone to Drift}
\label{sec:c2d}
A scan-to-map odometry registers the current scan against a map in which every point carries the elevation error and the pose error of the scan that inserted it.
For ground ahead of the vehicle, the map can only hold observations made from farther away, where \eqref{eq:cone} puts the ground lower than the current scan does; ground behind the vehicle has also been seen from close by.
Registering the cone of the scan to such a map tilts the scan nose-down by a small angle, and because the registered scan then extends the map, the tilt is not undone but accumulates at a constant rate per distance (Fig.~\ref{fig:geometry}b).
The asymmetry comes from the direction of travel and not from what the map keeps, which agrees with the test in Sec.~\ref{sec:law}.
This argument is an interpretation; what we establish empirically is the following law.

Let $r$ be the pitch drift rate of the estimate in \dpk, positive for a nose-down rotation and measured as described in Sec.~\ref{sec:driftrate}, when the correction $\delta$ is applied. Then
\begin{equation}
r(\delta) = \kappa\,(\dzero - \delta),
\label{eq:law}
\end{equation}
where $\dzero$ is the \emph{drift-zero}, the correction at which the host does not drift on that route, and $\kappa$ is a gain.
Sec.~\ref{sec:law} shows that \eqref{eq:law} holds over sweeps of $0.4\dgr$ with a coefficient of determination above 0.999, and that $\kappa$ lies between 17 and 35\,\dpk{} per degree for KISS-ICP and GenZ-ICP on the three public datasets.
The gain is an inverse length: with $\kappa=26$, the pitch error reaches the size of the offset itself after 38\,m of travel, which is of the order of the range at which ground is matched.
An uncorrected offset of $0.2\dgr$ thus causes about $5$\,\dpk, and the height error grows roughly quadratically with distance.
The drift is about the lateral axis; yaw drift does not respond to $\delta$.

\section{LEVEL}
\label{sec:level}

\begin{figure*}[t]
\centering
\includegraphics[width=\textwidth]{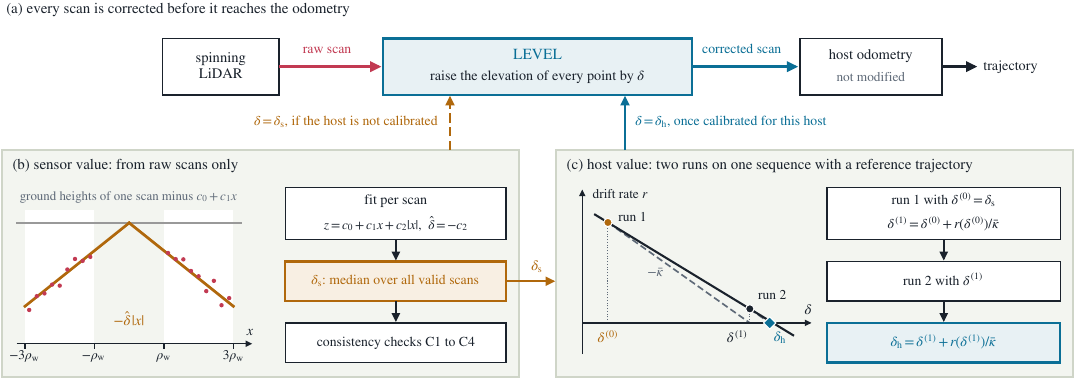}
\caption{Overview of LEVEL. (a) The elevation of every point is raised by $\delta$ before the scan reaches the unmodified host. (b) The sensor value $\dsens$ is estimated from the ground cone in raw scans. (c) The host value $\dhost$ is obtained from two runs of the host on one sequence with a reference trajectory; the nominal gain $\bar\kappa$ converts the drift rate into the next correction.}
\label{fig:overview}
\end{figure*}

LEVEL corrects the scans before they reach an unmodified host (Fig.~\ref{fig:overview}a, Sec.~\ref{sec:plugin}) and determines the offset $\delta$ at two levels.
The \emph{sensor value} $\dsens$ is a property of the sensor and is estimated from raw scans alone, without poses, inertial measurements or ground truth (Fig.~\ref{fig:overview}b, Sec.~\ref{sec:cone}).
The \emph{host value} $\dhost$ refines the sensor value for a particular host, using one sequence with a reference trajectory (Fig.~\ref{fig:overview}c, Sec.~\ref{sec:host}); it is obtained from the pitch drift rate defined in Sec.~\ref{sec:driftrate}, which also serves as an evaluation metric.

\subsection{Plug-In Correction}
\label{sec:plugin}
LEVEL acts as a preprocessing stage between the sensor driver and the host.
For a scan $\mathcal{P}=\{\mathbf{p}_j\}$, it replaces the position of every point according to \eqref{eq:corr} and leaves all other point attributes (intensity, ring index and per-point time stamp) as well as the order of the points unchanged.
Since \eqref{eq:corr} models an error of the sensor itself, the correction must be applied in the sensor frame at the time of measurement, that is, before motion compensation transforms the points into a common frame.
At this stage the correction is independent of the internal design of the host: deskewing, downsampling, registration and map management operate on the corrected scan without modification, so that any host that consumes raw point clouds can be used.
The computational cost is linear in the number of points, with the sine and cosine of $\delta$ evaluated once per scan and one square root and a few multiplications per point; for a scan of 131\,000 points it amounts to about 2\,ms on a single CPU core, which is negligible compared with the registration.
The value of $\delta$ is selected per sensor and host: the host value $\dhost$ if one has been calibrated for the host, and the sensor value $\dsens$ otherwise.

\subsection{Sensor Value: Ground-Cone Estimator}
\label{sec:cone}
The ground-cone estimator measures $\dtrue$ from the shape \eqref{eq:cone} of the ground in individual scans.
It assumes that the $x$ axis of the sensor points along the direction of travel, which a known mounting yaw restores otherwise, and that the ground is visible both ahead of and behind the vehicle; with one side only, the even cone term cannot be separated from the odd pitch term.

\textit{Range window.}
The estimator uses the points of a longitudinal strip $|y|\le1.5$\,m, $\rho_\mathrm{w}\le|x|<3\rho_\mathrm{w}$, on both sides of the sensor.
Since the cone is sampled only where lasers reach the ground, the window is defined by the number of such lasers rather than by a fixed distance.
With the median elevation $\alpha_i<0$ of laser $i$ and the sensor height $h$, both measured in the first scans of the drive, laser $i$ meets flat ground at the range
\begin{equation}
\rho_i = h/\tan(-\alpha_i),
\label{eq:range}
\end{equation}
and the window start is
\begin{equation}
\begin{gathered}
n(\rho)=\bigl|\{i : \rho\le\rho_i<3\rho\}\bigr|,\\
\rho_\mathrm{w}=\min\bigl\{\rho\in\mathcal{R} : n(\rho)\ge N_\mathrm{min}\bigr\},
\end{gathered}
\label{eq:window}
\end{equation}
where $\mathcal{R}=\{5,5.5,\dots,20\}$\,m and $N_\mathrm{min}=20$.
If the set in \eqref{eq:window} is empty, the estimator reports that it is not applicable to the sensor.
For sensors with many lasers at low elevations, \eqref{eq:window} yields $\rho_\mathrm{w}=5$\,m; the following description refers to this default window of 5 to 15\,m, and Sec.~\ref{sec:coneres} reports the windows selected for the sensors of this paper.

\textit{Ground extraction.}
Every fifth scan is used, and its strip is divided into bins $B_j$ of 1\,m along $x$.
In each bin with at least five points, the ground height $z_j$ is the median height of the points less than 10\,cm above the 10th percentile of the heights in the bin, and $x_j$ is the median position of these points.
A scan is used if its strip holds at least 60 points and each side has at least eight bins spanning at least 7\,m.

\textit{Per-scan model.}
The ground heights are described by
\begin{equation}
z_j = c_0 + c_1\,x_j + c_2\,|x_j| ,
\label{eq:fit}
\end{equation}
fitted by iteratively reweighted least squares with Huber weights \cite{huber1964robust} (tuning constant 1.345, scale from the median absolute residual); a scan whose residual scale exceeds 4\,cm is rejected.
The constant $c_0$ absorbs the sensor height and the odd term $c_1x$ the pitch of the sensor relative to the road, whether it stems from mounting, suspension or slope.
The even term is the cone \eqref{eq:cone}, so that a valid scan $f$ yields $\hat\delta_f=-c_2$, and the sensor value is the median $\dsens=\operatorname{med}_f\hat\delta_f$ over all valid scans.
Scans recorded at standstill would weight a single patch of road many times; they are discarded when the voxel occupancy of two consecutive scans overlaps by more than 70\,\%, a criterion that requires no poses.
The standard error of $\dsens$ is obtained by a block bootstrap over blocks of 50 scans.

\textit{Consistency checks.}
Vertical road curvature is also even in $x$ and, within the window, nearly collinear with the cone; it cancels only partly over a drive, so that short drives are unreliable (Sec.~\ref{sec:coneres}).
The estimator therefore reports four checks, to which Sec.~\ref{sec:exp} refers: (C1) at least 300 valid scans and a standard error below $0.01\dgr$; (C2) agreement within $0.03\dgr$ between the estimates from the first and the last 70\,\% of the window; (C3) a standard deviation below $0.02\dgr$ between drives; and (C4) a standard deviation below $0.03\dgr$ of the offsets of the individual lasers, computed from their residuals to the fitted plane.
A violated check does not reject the estimate but marks it as unreliable: C1 and C3 call for more or longer drives, whereas C2 and C4 show that the result depends on the range or on the lasers at which the ground is observed and does not represent an offset common to all beams.
Such a value can still start the host calibration (Sec.~\ref{sec:host}), which is largely insensitive to its starting point, but applied on its own it may even increase the drift (Sec.~\ref{sec:sensonly}).

\textit{Choice of the window.}
Two effects favour a window close to the sensor.
First, the deviation of the road from a plane caused by vertical curvature grows quadratically with range, whereas the cone grows only linearly, so that their ratio increases with distance.
Second, distant ground is visible mainly where the road is flat or concave; a wide window therefore samples scans of a particular road geometry preferentially and biases the median, and a window of 5 to 35\,m fails the consistency checks for this reason.
The window thus spans a fixed range ratio of three and is moved outward only as far as needed to reach $N_\mathrm{min}$ lasers.

\subsection{Host Value: Two-Run Drift-Zero}
\label{sec:host}
A host is in general not drift-free at the sensor value (Sec.~\ref{sec:hostres}).
Given one sequence with a reference trajectory, its drift-zero follows from the drift law \eqref{eq:law} by a fixed-point iteration that starts at $\delta^{(0)}=\dsens$:
\begin{equation}
\delta^{(i+1)} = \delta^{(i)} + r\bigl(\delta^{(i)}\bigr)/\bar\kappa,\qquad i=0,1,
\label{eq:tworun}
\end{equation}
where $r(\delta^{(i)})$ is the drift rate of the host run with correction $\delta^{(i)}$ and $\bar\kappa=26$ is a nominal gain; the host value is $\dhost=\delta^{(2)}$.
Inserting \eqref{eq:law} gives
\begin{equation}
\delta^{(i+1)}-\dzero = \bigl(1-\kappa/\bar\kappa\bigr)\bigl(\delta^{(i)}-\dzero\bigr),
\label{eq:contract}
\end{equation}
so that the two runs at $\delta^{(0)}$ and $\delta^{(1)}$ reduce the initial distance to the drift-zero by the factor $(1-\kappa/\bar\kappa)^2$; if $\kappa$ deviates from $\bar\kappa$ by up to 20\,\%, at most 4\,\% of the initial distance remains.
The two runs also provide the secant slope $\hat\kappa=-\bigl(r(\delta^{(1)})-r(\delta^{(0)})\bigr)/\bigl(\delta^{(1)}-\delta^{(0)}\bigr)$, which estimates the gain; a negative value indicates an error in the reference or in the time stamps.
The nominal gain is representative of KISS-ICP and GenZ-ICP (Sec.~\ref{sec:law}); a gain known from an earlier calibration on the same sensor takes its place.
If the gain is unknown, or if the start lies far from the drift-zero, the second step uses $\hat\kappa$ instead.
Since the drift-zero varies between routes, the choice of the calibration sequence limits the accuracy of $\dhost$ (Sec.~\ref{sec:hostres}).

\subsection{Pitch Drift Rate}
\label{sec:driftrate}
The estimated trajectory is interpolated at the time stamps of the reference.
For consecutive, non-overlapping pairs of poses $k$ ten scans apart, let $\mathbf{e}_k$ be the rotation vector of the error of the estimated relative rotation in the body frame, $\varphi_k$ the yaw increment of the reference and $s_k$ the travelled distance.
The model
\begin{equation}
\mathbf{e}_k = \mathbf{b}_0\,\varphi_k + \mathbf{b}_1\,s_k + \boldsymbol{\varepsilon}_k
\label{eq:driftfit}
\end{equation}
is fitted by least squares without intercept.
The term $\mathbf{b}_0$ absorbs a constant misalignment between the body frame of the reference and the LiDAR frame, which would otherwise leak into roll and pitch whenever the vehicle turns.
The drift rate is $r=\mathbf{n}^\top\mathbf{b}_1$, where $\mathbf{n}$ is the lateral body axis, i.e., the horizontal axis perpendicular to the mean direction of travel in the body frame.
If the reference provides positions only, as real-time kinematic (RTK) satellite positioning does, the height error along the route is instead fitted with the profile that a constant pitch rate in the body frame produces on the reference path, together with an initial tilt and an offset.

\section{Experiments}
\label{sec:exp}

\subsection{Setup}
\label{sec:setup}
\textbf{Data.}
KITTI odometry \cite{geiger2012kitti}: sequences 00 to 10 (\kitKm\,km), Velodyne HDL-64E at 10\,Hz, scans already motion-compensated, official reference poses.
Odyssey \cite{odyssey}: \odyN{} sequences (\odyKm\,km) recorded with a 128-beam Ouster OS1 at 10\,Hz, with a reference from a navigation-grade inertial navigation system aided by RTK: eleven routes in city, suburban, country-road, highway, tunnel and parking-garage traffic, each recorded three times.
The per-sequence comparison (Table~\ref{tab:odyssey}) uses all recordings; every other analysis uses only the first recording of each route (names ending in 1).
Boreas-RT \cite{lisus2026boreasrt}, the road-trip extension of Boreas \cite{burnett2023boreas}: two drives of its 2024 campaign, 2024-12-03-13-13 (\borKmCal\,km) and 2024-12-04-11-45 (\borKmTest\,km), recorded with a 128-beam Velodyne Alpha Prime at 10\,Hz with per-point time stamps, with the post-processed GNSS/INS pose of the LiDAR provided with the dataset as reference.
The $x$ axis of this LiDAR is rotated by $47.3\dgr$ from the direction of travel (calibration file of the dataset); the ground-cone estimator rotates the points by this angle.
Test vehicle: a 128-beam Ouster at 10\,Hz, mounted 2.1\,m above the road, with RTK positions as the reference, operated in two column modes that we calibrate separately.
In 1024-column mode, one 17.6\,km drive provides a calibration segment (A, 3.5\,km) and a later test segment (B, \ownKmB\,km).
In 2048-column mode, a 3.4\,km segment of one drive is used for calibration, and the test segment (C, \ownKmC\,km) is the 1000\,s with the best RTK coverage of a drive recorded two days later.

\textbf{Hosts.}
KISS-ICP v0.3.0 \cite{vizzo2023kiss} is run through an offline driver that calls the unmodified C++ pipeline, with a voxel size of 1\,m, ranges from 3 to 100\,m (the default minimum is 5\,m) and constant-velocity motion compensation for raw scans.
GenZ-ICP \cite{lee2025genz} is run as its ROS node with the official KITTI configuration on all data, with motion compensation enabled for raw scans; each scan is published after the pose of the previous one has been received.
The correction \eqref{eq:corr} is applied while the scans are read; with the ROS node of LEVEL instead, the trajectories on KITTI~04 agree to within 3.5\,cm.
Both hosts are deterministic in this setup, so that one run per configuration suffices.

\textbf{Protocol.}
Each sensor is calibrated on a single sequence (KITTI~00, Odyssey Theater1, Boreas-RT \mbox{2024-12-03-13-13} and one segment per column mode of the test vehicle) and tested on all others.
The two Boreas-RT drives are the longest of the 2024 campaign and were selected before any run; the intrinsic calibration of the sensor is the same for both.
The range window and the limits of the checks C1 to C4 were set on KITTI and on seven Odyssey sequences (Theater1, Beltway1, InnerCity1, CountryRoad1, Highway1 and HighwayTunnel1/2), and the other Odyssey sequences were processed only afterwards; Sec.~\ref{sec:odyres} compares the two groups of test sequences.
The Tunnel sequences are listed but not averaged, because LiDAR-only registration is degenerate inside a tunnel.
The ParkingGarage recordings are not averaged either: on their spiral ramps (0.6\,km, 14\,m of climb, about $2900\dgr$ of turning) a pitch drift of another origin remains with and without correction; Sec.~\ref{sec:odyres} also gives the means that include them.

\textbf{Metrics.}
The ATE is the position RMSE after rigid alignment of the whole trajectory \cite{sturm2012benchmark,umeyama1991least,zhang2018tutorial}.
We distinguish two height errors, both along the vertical $\mathbf{u}$ given by the reference; on KITTI, whose odometry ground truth lacks the direction of gravity, the $z$ axis of the first LiDAR pose is used.
The \emph{aligned height error}, the RMSE of the vertical component of the ATE residual, is comparable with the literature, but the alignment absorbs a large part of the accumulated tilt.
The \emph{accumulated height error} retains it: the estimate is placed on the first reference pose and compared without further alignment,
\begin{equation}
\begin{gathered}
e_i = \mathbf{u}^\top\bigl[\mathbf{A}\,(\mathbf{t}_i-\mathbf{t}_0) - (\bar{\mathbf{t}}_i-\bar{\mathbf{t}}_0)\bigr] + d_i^2/(2R_\mathrm{E}),\\
\mathbf{A} = \bar{\mathbf{R}}_0\,\mathbf{Q}\,\mathbf{R}_0^\top,
\end{gathered}
\label{eq:start}
\end{equation}
where $(\mathbf{R}_i,\mathbf{t}_i)$ and $(\bar{\mathbf{R}}_i,\bar{\mathbf{t}}_i)$ are the estimated and the reference poses and $\mathbf{Q}$ is the rotation from the LiDAR frame to the body frame of the reference (identity on KITTI and Boreas-RT; on Odyssey a tilt of \odyTilt$\dgr$, estimated from $\mathbf{b}_0$ in \eqref{eq:driftfit}).
The last term, with the horizontal distance $d_i$ from the start and the Earth radius $R_\mathrm{E}$, accounts for the curvature of the Earth, because the references give altitudes; it is omitted on Boreas-RT, whose reference is Cartesian and for which $\mathbf{u}$ is the local vertical at the start.
The figures show $e_i$ along the route and the tables its RMS.
Under a constant pitch drift $e_i$ grows with the square of the distance, so that the longest sequences dominate its mean.

The pitch drift rate $r$ is defined in Sec.~\ref{sec:driftrate}; on Odyssey Theater1 its attitude-based and position-only variants agree within $0.05$\,\dpk.
On KITTI we add the official relative rotation error $r_\mathrm{rel}$; on Odyssey a \emph{local} error, the median position RMSE of 100\,m segments after aligning each segment.

\subsection{Drift Law}
\label{sec:law}
\begin{figure}[t]
\centering
\includegraphics[width=\columnwidth]{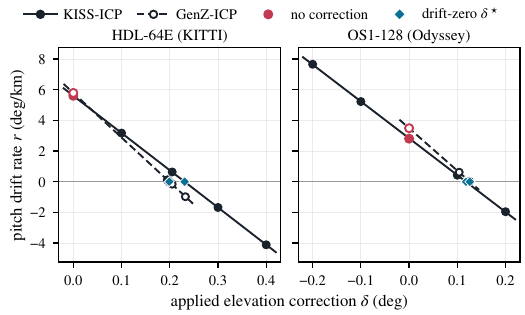}
\caption{Pitch drift rate versus the applied elevation correction, with linear fits. KISS-ICP on KITTI~01 and Odyssey Highway1, GenZ-ICP on KITTI~00 and Odyssey HighwayTunnel1 (the three runs without correction, with the sensor value and with the host value). The diamonds mark the zero crossings, i.e., the drift-zero $\dzero$ of each host on that sequence.}
\label{fig:law}
\end{figure}

Fig.~\ref{fig:law} shows the drift rate of KISS-ICP for corrections from 0 to $0.4\dgr$ on the HDL-64E and from $-0.2\dgr$ to $0.2\dgr$ on the OS1, and of GenZ-ICP from 0 to $0.23\dgr$ on the HDL-64E and, with the three runs of the evaluation on the longest route, from 0 to $0.125\dgr$ on the OS1.
The response is linear: the fits have slopes of $-24.3$, $-24.0$, $-29.1$ and $-27.7$\,\dpk{} per degree and coefficients of determination above 0.9999.
Over all sequences, with two to fifteen runs per sequence, the gain $\kappa$ is \kapKissKit{} for KISS-ICP and \kapGenzKit{} for GenZ-ICP on the HDL-64E, and \kapKissOdy{} and \kapGenzOdy{} on the OS1; fits with three or more runs have a root-mean-square residual of at most 0.035\,\dpk.
On the test vehicle, the position-based drift metric yields gains of 20.5 to 23.7.
In the wide sweeps the yaw drift changes by less than $0.2$\,\dpk{} per degree.

On Boreas-RT the two calibration runs of each host (Sec.~\ref{sec:hostres}) give secant slopes of \borKissSecant{} and \borGenzSecant\,\dpk{} per degree, below the other sensors.
Few lasers of the Alpha Prime reach the ground near the vehicle (Sec.~\ref{sec:coneres}), so the ground is matched at longer range, which agrees with the reading of $\kappa$ as an inverse length (Sec.~\ref{sec:c2d}).

KISS-ICP and GenZ-ICP share their voxel map and downsampling; Sec.~\ref{sec:others} shows that four pipelines of different design follow the same law.

The gain does not depend on the map maintenance: variants of KISS-ICP that keep 5, 20 or 80 points per map voxel, or that replace map points in favour of those seen at short range or recently, give $\kappa=23.1\pm0.9$ over Theater1, Highway1, KITTI~01 and KITTI~05 (measured on 100\,m windows), and none of them lowers it by more than 7.4\,\%.

\subsection{Ground-Cone Calibration}
\label{sec:coneres}

\begin{figure}[t]
\centering
\includegraphics[width=\columnwidth]{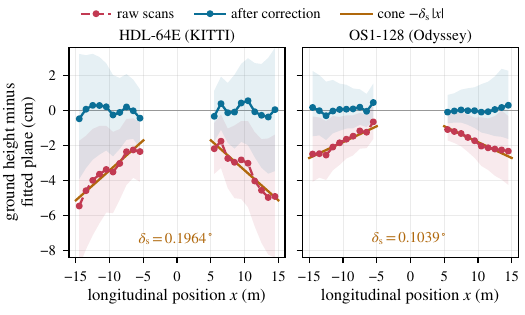}
\caption{Ground height minus the fitted plane part $c_0+c_1x$, median and quartiles over the valid scans of KITTI~00 to 10 and of Odyssey Theater1 (rows 2 and 3 of Table~\ref{tab:cone}), in raw scans and after correction with the estimate of that row. Straight lines: the cone \eqref{eq:cone} with this estimate.}
\label{fig:ground}
\end{figure}

\begin{figure}[t]
\centering
\includegraphics[width=\columnwidth]{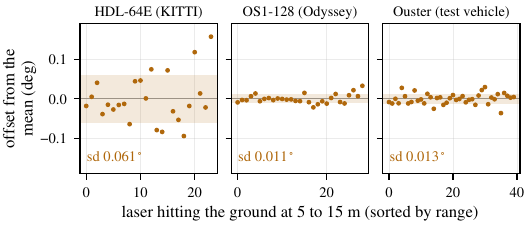}
\caption{Offsets of the individual lasers that hit the ground at 5 to 15\,m, relative to their mean, pooled over KITTI~00 to 10, the suffix-1 Odyssey sequences (row 4 of Table~\ref{tab:cone}) and the 17.6\,km drive of the test vehicle. Shaded: one standard deviation. The per-laser pattern of the HDL-64E is five times larger than that of the Ouster units.}
\label{fig:rings}
\end{figure}

Fig.~\ref{fig:ground} shows the cone.
After removing the plane terms of \eqref{eq:fit}, the median ground profile over many scans falls off linearly on both sides of the sensor, by 5\,cm at 15\,m on the HDL-64E and by 3\,cm on the OS1, and is flat after the correction.
Table~\ref{tab:cone} lists the estimates.
For the HDL-64E on KITTI~00 and the OS1 on Theater1, \eqref{eq:window} selects the default window, with 27 and 39 lasers reaching the ground between 5 and 15\,m; the Ouster of the test vehicle has 40 such lasers (Fig.~\ref{fig:rings}), so its window is also 5 to 15\,m.
The estimator recovers a known offset: raising all points of a subset of scans by $0.2\dgr$ lowers the estimate by $0.198\dgr$ to $0.207\dgr$.

\begin{table}[t]
\centering
\caption{Ground-Cone Estimates of the Sensor Value (Degrees)}
\label{tab:cone}
\footnotesize
\setlength{\tabcolsep}{2pt}
\fitcol{%
\begin{tabular}{@{}lrccc@{}}
\toprule
Data & Scans$^{a}$ & $\dsens$ $\pm$ s.e. & Near / far$^{b}$ & Ring sd$^{c}$ \\
\midrule
HDL-64E, KITTI 00           & 842  & $0.2324\pm0.0099$ & \coneKitNear{} / \coneKitFar & \coneKitRing \\
HDL-64E, KITTI 00--10       & 4322 & $0.1964\pm0.0066$ & \coneKitPoolNear{} / \coneKitPoolFar & 0.061 \\
OS1, Theater1               & 517  & $0.1039\pm0.0105$ & 0.106 / 0.100 & 0.011 \\
Alpha Prime$^{e}$ & \borSensValid & $\borSens\pm\borSensSe$ & \borNear{} / \borFar & \borRing \\
OS1, suffix 1$^{d}$         & \conePoolValid & $\conePoolDelta\pm\conePoolSe$ & \conePoolNear{} / \conePoolFar & \conePoolRing \\
Test veh., 1024$^{f}$, seg.~A & 1054 & $0.0949\pm0.0074$ & 0.101 / 0.092 & 0.015 \\
Test veh., 1024, 17.6\,km & 3252 & $0.0971\pm0.0035$ & 0.103 / 0.094 & 0.013 \\
Test veh., 2048, 3.4\,km & 1262 & $0.0962\pm0.0113$ & 0.108 / 0.085 & 0.014 \\
\bottomrule
\end{tabular}}

\smallskip
{\scriptsize $^{a}$Valid scans among every fifth scan; KITTI without the standstill test, which changes the two estimates by \coneKitStill$\dgr$ and \coneKitPoolStill$\dgr$. $^{b}$Windows of 5--12\,m and 8--15\,m. $^{c}$Standard deviation of the per-laser offsets. $^{d}$All suffix-1 sequences except Tunnel1. $^{e}$Boreas-RT 2024-12-03-13-13, window \borWinLo--\borWinHi\,m; near / far: first / last 70\,\% of it. $^{f}$Column mode.\par}
\end{table}

On the Ouster data all applicable checks pass, except that the two shortest drives, Theater1 and the 3.4\,km segment, miss the standard-error limit of C1 narrowly, and that the pooled OS1 value fails the between-drive check C3 (spread $0.032\dgr$), only because it includes ParkingGarage1; without that drive the spread is $0.018\dgr$ and C3 passes.
The two recording modes of the test vehicle, measured on different days and routes, agree within their uncertainty.
A single drive is nevertheless a noisy sample: the suffix-1 Odyssey sequences taken one at a time give \coneOdyMin$\dgr$ (\coneOdyMinSeq) to \coneOdyMax$\dgr$ (\coneOdyMaxSeq), with the calibration sequence Theater1 the \coneOdyRank{} of these \coneOdyN{} values, and only their pooled value has a standard error of \conePoolSe$\dgr$.
In ParkingGarage1 only \conePgValid{} scans see enough flat ground and the checks fail, and in Tunnel1, recorded mostly at standstill, the per-laser check C4 fails.

On the HDL-64E the checks mark the estimate as unreliable.
Single sequences range from $0.13\dgr$ to $0.23\dgr$ (C3), the near and far windows disagree by \coneKitPoolGap$\dgr$ over all sequences and by \coneKitGap$\dgr$ on sequence 00 (C2), and the spread between the lasers is twice its limit (C4).
Fig.~\ref{fig:rings} reveals the cause.
The lasers that hit the ground between 5 and 15\,m carry individual errors, in elevation or in range, which the ground cannot tell apart, equivalent to offsets with a standard deviation of $0.06\dgr$.
This spread is five times that of the Ouster units, and the pattern repeats across sequences (mean pairwise correlation 0.94 over ten sequences).
A single common offset is then only an average, and its value depends on which lasers observe the ground; propagated through \eqref{eq:fit}, the spread corresponds to a systematic uncertainty of \coneKitSyst$\dgr$.
Following the protocol, the sensor value of the HDL-64E is that of sequence 00 alone, $0.2324\dgr$.
The value pooled over all eleven sequences, $0.1964\dgr$, is listed for reference only, since it uses the test sequences; it lies close to the host values found below, so on this sensor the ground cone becomes usable only after averaging many routes, and we recommend the host value.

The Alpha Prime of Boreas-RT shows why the window follows the number of lasers.
With the sensor mounted \borHeight\,m above the road, only \borLasersFive{} of its 128 lasers reach the ground between 5 and 15\,m, because most of them are concentrated near the horizon.
A fixed window of 5 to 15\,m yields $\borFixSens\dgr$ and violates three checks: the seven lasers carry individual offsets between $-0.09\dgr$ and $+0.04\dgr$, the same ahead of and behind the vehicle and on both drives, and their average does not represent the sensor.
Equation \eqref{eq:window} moves the window to \borWinLo--\borWinHi\,m (\borWinLasers{} lasers), where the estimate is $\borSens\pm\borSensSe\dgr$ on the calibration drive and $\borTestSens\pm\borTestSensSe\dgr$ on the test drive (window \borTestWinLo--\borTestWinHi\,m).
On the calibration drive C2 and C4 miss their limits narrowly (near and far \borNear$\dgr$ and \borFar$\dgr$, laser spread \borRing$\dgr$); on the test drive all checks pass.

In summary, only one of the five sensor values used below (Table~\ref{tab:values}), that of segment~A, passes all applicable checks.
Theater1 and the 3.4\,km segment miss C1 and the Alpha Prime misses C2 and C4, all narrowly; the HDL-64E exceeds the limits of C2 and C4 by more than a factor of two.
Sec.~\ref{sec:sensonly} and~\ref{sec:own} nevertheless evaluate all five without host calibration.

\subsection{Host Calibration}
\label{sec:hostres}

\begin{table}[t]
\centering
\caption{Calibrated Elevation Offsets (Degrees)}
\label{tab:values}
\footnotesize
\setlength{\tabcolsep}{2.5pt}
\fitcol{%
\begin{tabular}{@{}lcccl@{}}
\toprule
 & & \multicolumn{2}{c}{$\dhost$} & \\
\cmidrule(lr){3-4}
Sensor & $\dsens$ & KISS-ICP & GenZ-ICP & Calibration data \\
\midrule
HDL-64E (KITTI)   & 0.2324$^{a}$ & 0.2022 & 0.1997 & KITTI 00, 3.7\,km \\
OS1 (Odyssey)     & 0.1039 & 0.1260 & 0.1251 & Theater1, 2.5\,km \\
Alpha Prime (Boreas) & $\borSens^{c}$ & \borKissHost & \borGenzHost & 12-03-13-13, \borKmCal\,km \\
Test veh., 1024 col. & 0.0949 & 0.1357 & 0.1190 & segment A, 3.5\,km \\
Test veh., 2048 col. & 0.0962 & 0.135$^{b}$ & 0.1388 & 3.4\,km \\
\bottomrule
\end{tabular}}

\smallskip
{\scriptsize $^{a}$Sequence 00; pooled over 00--10: 0.1964. $^{b}$From four runs. $^{c}$Window \borWinLo--\borWinHi\,m (Sec.~\ref{sec:cone}). The first run was made at $\dsens$, except for KISS-ICP on Theater1 ($0.1214\dgr$) and the 1024-column mode ($0.0971\dgr$), which changes $\dhost$ by less than $0.0002\dgr$.\par}
\end{table}

\begin{table*}[t]
\centering
\caption{KITTI: Host Odometry Without (Off) and With (On) LEVEL at the Host Value Calibrated on Sequence 00}
\label{tab:kitti}
\footnotesize
\setlength{\tabcolsep}{2.5pt}
\fittext{\begin{tabular}{@{}lr@{\hspace{7.5pt}}rr@{\hspace{7.5pt}}rr@{\hspace{7.5pt}}rr@{\hspace{7.5pt}}rr@{\hspace{7.5pt}}rr@{\hspace{18pt}}rr@{\hspace{7.5pt}}rr@{\hspace{7.5pt}}rr@{\hspace{7.5pt}}rr@{\hspace{7.5pt}}rr@{}}
\toprule
 & & \multicolumn{10}{c@{\hspace{18pt}}}{KISS-ICP} & \multicolumn{10}{c@{}}{GenZ-ICP} \\
\cmidrule(r{18pt}){3-12}\cmidrule{13-22}
 & & \multicolumn{2}{c@{\hspace{7.5pt}}}{ATE} & \multicolumn{2}{c@{\hspace{7.5pt}}}{$r_\mathrm{rel}$} & \multicolumn{2}{c@{\hspace{7.5pt}}}{align.} & \multicolumn{2}{c@{\hspace{7.5pt}}}{acc.} & \multicolumn{2}{c@{\hspace{18pt}}}{drift} & \multicolumn{2}{c@{\hspace{7.5pt}}}{ATE} & \multicolumn{2}{c@{\hspace{7.5pt}}}{$r_\mathrm{rel}$} & \multicolumn{2}{c@{\hspace{7.5pt}}}{align.} & \multicolumn{2}{c@{\hspace{7.5pt}}}{acc.} & \multicolumn{2}{c@{}}{drift} \\
Seq. & km & off & on & off & on & off & on & off & on & off & on & off & on & off & on & off & on & off & on & off & on \\
\midrule
00$^\dagger$ & 3.72 & 4.21 & 3.73 & 0.405 & 0.186 & 2.12 & 1.29 & 11.0 & 4.51 & $+$5.48 & $-$0.05 & 3.62 & 3.46 & 0.411 & 0.170 & 1.89 & 1.33 & 9.46 & 4.25 & $+$5.79 & $-$0.03 \\
\midrule
01 & 2.45 & 20.16 & 3.84 & 0.546 & 0.116 & 20.09 & 3.01 & 119 & 9.76 & $+$5.60 & $+$0.69 & 20.55 & 2.94 & 0.556 & 0.090 & 20.51 & 2.58 & 121 & 7.76 & $+$5.72 & $+$0.61 \\
02 & 5.07 & 7.77 & 6.72 & 0.440 & 0.150 & 4.82 & 2.45 & 28.8 & 5.58 & $+$5.34 & $+$0.01 & 6.39 & 4.89 & 0.430 & 0.125 & 4.07 & 1.07 & 25.5 & 2.10 & $+$5.38 & $-$0.13 \\
03 & 0.56 & 0.84 & 0.43 & 0.524 & 0.158 & 0.73 & 0.12 & 3.82 & 1.99 & $+$5.06 & $+$0.13 & 0.89 & 0.58 & 0.512 & 0.157 & 0.71 & 0.12 & 4.09 & 1.46 & $+$5.05 & $+$0.07 \\
04 & 0.39 & 0.46 & 0.27 & 0.570 & 0.145 & 0.26 & 0.06 & 3.03 & 0.27 & $+$5.37 & $+$0.04 & 0.43 & 0.25 & 0.551 & 0.075 & 0.24 & 0.09 & 3.05 & 0.30 & $+$5.32 & $-$0.05 \\
05 & 2.21 & 1.93 & 1.53 & 0.373 & 0.144 & 1.59 & 1.00 & 5.03 & 2.50 & $+$5.50 & $+$0.05 & 1.63 & 1.30 & 0.350 & 0.114 & 1.40 & 0.89 & 4.18 & 1.75 & $+$5.72 & $-$0.01 \\
06 & 1.23 & 0.90 & 0.39 & 0.334 & 0.078 & 0.83 & 0.06 & 2.34 & 0.49 & $+$5.40 & $+$0.27 & 0.91 & 0.33 & 0.339 & 0.071 & 0.84 & 0.07 & 2.35 & 0.53 & $+$5.55 & $+$0.36 \\
07 & 0.69 & 0.34 & 0.30 & 0.365 & 0.162 & 0.24 & 0.12 & 0.93 & 0.30 & $+$5.06 & $-$0.51 & 0.49 & 0.39 & 0.368 & 0.161 & 0.39 & 0.20 & 1.17 & 0.42 & $+$5.55 & $-$0.45 \\
08 & 3.22 & 4.08 & 2.28 & 0.410 & 0.183 & 3.77 & 1.68 & 8.35 & 2.91 & $+$4.92 & $-$0.25 & 3.79 & 2.05 & 0.384 & 0.165 & 3.50 & 1.53 & 9.11 & 3.21 & $+$4.85 & $-$0.46 \\
09 & 1.70 & 1.92 & 1.42 & 0.440 & 0.126 & 1.44 & 0.95 & 7.59 & 2.01 & $+$5.34 & $-$0.06 & 1.40 & 1.07 & 0.436 & 0.090 & 1.26 & 0.84 & 7.16 & 1.44 & $+$5.39 & $-$0.13 \\
10 & 0.92 & 1.82 & 0.78 & 0.549 & 0.198 & 1.66 & 0.32 & 13.6 & 2.19 & $+$5.44 & $-$0.08 & 1.74 & 0.70 & 0.493 & 0.139 & 1.62 & 0.32 & 11.2 & 0.70 & $+$5.37 & $-$0.37 \\
\midrule
Mean &  & 4.02 & 1.80 & 0.455 & 0.146 & 3.54 & 0.98 & 19.3 & 2.80 & 5.31 & 0.21 & 3.82 & 1.45 & 0.442 & 0.119 & 3.45 & 0.77 & 18.9 & 1.97 & 5.39 & 0.27 \\
\multicolumn{2}{@{}l}{Mean, $0.205\dgr$} &  & 1.77 &  & 0.145 &  & 0.95 &  & 2.65 &  & 0.22 &  & 1.45 &  & 0.119 &  & 0.76 &  & 1.85 &  & 0.34 \\
\bottomrule
\end{tabular}
}

\smallskip
{\scriptsize Align., acc.: aligned and accumulated height error (Sec.~\ref{sec:setup}) in m. ATE in m, $r_\mathrm{rel}$ in $\dgr$/100\,m, signed pitch drift rate in \dpk. $^\dagger$Calibration sequence, not in the means. The accumulated error of sequence 08 starts at 22\,s (see text). Means of the drift columns are over absolute values. Last row: both hosts with the literature value $0.205\dgr$.}
\end{table*}

Table~\ref{tab:values} gives the calibrated values.
Two runs are sufficient to reach the drift-zero of a host.
For KISS-ICP the results on KITTI~00 and Theater1, $0.2022\dgr$ and $0.1260\dgr$, agree with linear fits to 15 and seven runs ($0.2016\dgr$ and $0.1266\dgr$) within the resolution of about $0.001\dgr$ that corresponds to the fit residual of 0.03\,\dpk; for GenZ-ICP the second step changed the value by $0.005\dgr$ on KITTI~00 and by $0.0001\dgr$ on Theater1.
On Boreas-RT the measured slopes, \borKissSecant{} and \borGenzSecant, are a third below $\bar\kappa$, and the host values lie \stepDiffBor$\dgr$ below the drift-zeros that these slopes give (\borKissZero$\dgr$ and \borGenzZero$\dgr$).
From a poor start the measured slope becomes essential: from the fixed-window value, $0.16\dgr$ away, it leads to \borFixKissZero$\dgr$ and \borFixGenzZero$\dgr$ after two runs, whereas the nominal gain stops at \borFixKissHost$\dgr$ and \borFixGenzHost$\dgr$, with 11\,\% of the distance left.
On the test vehicle, $\bar\kappa=21$ from an earlier calibration takes the place of the nominal gain (secant slopes 20.5 to 23.7).
Apart from Boreas-RT, the treatment of the second step is uncritical: with the measured slope, the host values in Table~\ref{tab:values} would change by at most \stepDiffMax$\dgr$.

\begin{figure}[t]
\centering
\includegraphics[width=\columnwidth]{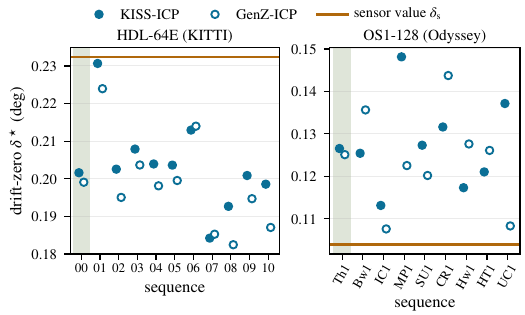}
\caption{Drift-zero $\dzero$ of each host on each sequence, from linear fits of the drift rate. Shaded: calibration sequence. Horizontal line: sensor value from the ground cone. Odyssey: suffix-1 sequences except the tunnel and ParkingGarage1 (Sec.~\ref{sec:odyres}).}
\label{fig:zeros}
\end{figure}

Three observations can be made.
First, on the Ouster units the host values of KISS-ICP and GenZ-ICP lie above the sensor value, by $0.021\dgr$ and $0.022\dgr$ on the OS1 and by $0.024\dgr$ to $0.043\dgr$ on the test vehicle; on the HDL-64E they lie $0.03\dgr$ below the value of sequence 00 and within $0.006\dgr$ of the pooled one.
Other hosts can sit below the sensor value, such as MAD-ICP on Theater1 (Sec.~\ref{sec:others}).
The shift depends on both the host and the sensor and is therefore not a transferable constant.
Second, the calibrated KITTI values, $0.2022\dgr$ and $0.1997\dgr$, are within $0.006\dgr$ of the $0.205\dgr$ used in the literature.
Third, the drift-zero depends on the route (Fig.~\ref{fig:zeros}).
Over the KITTI sequences it has a standard deviation of \zsdKissKit$\dgr$ for KISS-ICP and \zsdGenzKit$\dgr$ for GenZ-ICP, and the two hosts deviate together (correlation \zeroCorr), with the highway sequence 01 highest.
On the Odyssey sequences it ranges from \zrangeKissOdy{} for KISS-ICP (standard deviation \zsdKissOdy$\dgr$) and from \zrangeGenzOdy{} for GenZ-ICP (\zsdGenzOdy$\dgr$); there the deviations of the two hosts are not correlated (\zeroCorrOdy{} over \zeroCorrOdyN{} sequences).
A value calibrated on one route is thus uncertain by about $0.01\dgr$, or $0.3$\,\dpk.

Consequently, the choice of the calibration sequence matters.
With each sequence in turn as the calibration sequence, the fits of Sec.~\ref{sec:law} predict a mean absolute drift on the others between \looKissKitMin{} and \looKissKitMax\,\dpk{} for KISS-ICP on KITTI (median \looKissKitMed) and between \looKissOdyMin{} and \looKissOdyMax\,\dpk{} on Odyssey (median \looKissOdyMed).
The calibration sequences used in this paper give \looKissKitCal{} and \looKissOdyCal; on KITTI, sequence 00 is among the best choices and the highway sequence 01 would be the worst.
On Odyssey the worst choice would be Marketplace1 for KISS-ICP (\looKissOdyMax\,\dpk) and CountryRoad1 for GenZ-ICP (\looGenzOdyMax\,\dpk), neither of them a highway.

\subsection{Odometry Results on KITTI}

On KITTI the hosts are normally run with the $0.205\dgr$ correction, so the comparison in Table~\ref{tab:kitti} is against scans without it.
Every metric improves on all ten test sequences for both hosts.
For KISS-ICP the mean pitch drift falls from \kitKissTiltNone{} to \kitKissTiltHost\,\dpk, the aligned height error from \kitKissZNone{} to \kitKissZHost\,m, $r_\mathrm{rel}$ from \kitKissRrelNone{} to \kitKissRrelHost\,$\dgr$/100\,m and the ATE from \kitKissAteNone{} to \kitKissAteHost\,m; for GenZ-ICP the same quantities go from \kitGenzTiltNone{} to \kitGenzTiltHost, \kitGenzZNone{} to \kitGenzZHost, \kitGenzRrelNone{} to \kitGenzRrelHost{} and \kitGenzAteNone{} to \kitGenzAteHost.
The accumulated height error falls from \accKissKitMeanNone{} to \accKissKitMeanHost\,m for KISS-ICP and from \accGenzKitMeanNone{} to \accGenzKitMeanHost\,m for GenZ-ICP; it decreases on all ten test sequences for both hosts.
The official translation error falls from \kitKissTrelNone{} to \kitKissTrelHost\,\% and from \kitGenzTrelNone{} to \kitGenzTrelHost\,\%.
The last row of the table shows that these results are equivalent to those obtained with the literature value.
For these two hosts, LEVEL therefore does not outperform the established constant on KITTI; rather, it recovers the constant from a single sequence and explains its origin.
The residual drift of both hosts is largest on the highway sequence 01, whose drift-zero lies furthest from that of sequence 00 (Fig.~\ref{fig:zeros}).

\begin{figure*}[t]
\centering
\includegraphics[width=\textwidth]{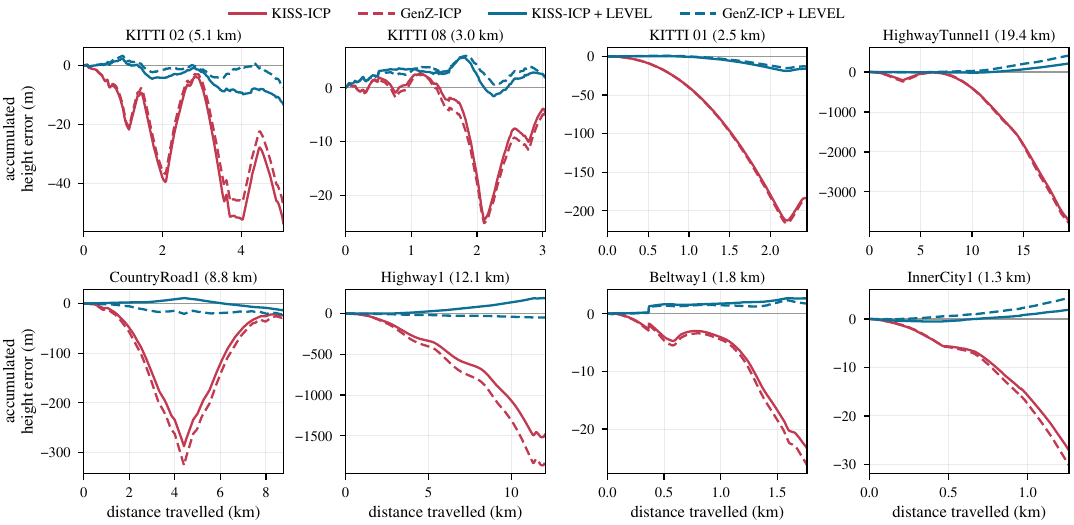}
\caption{Accumulated height error \eqref{eq:start} along the route, without and with LEVEL at the host value. First three panels: KITTI test sequences 02, 08 (from 22\,s on, see text) and 01. Remaining panels: the suffix-1 Odyssey test sequences longer than 1.2\,km, except Suburb1 (Fig.~\ref{fig:teaser}). The other test sequences are listed in Tables~\ref{tab:kitti} and~\ref{tab:odyssey}. Every panel has its own vertical scale.}
\label{fig:heights}
\end{figure*}

The first three panels of Fig.~\ref{fig:heights} show the error accumulated along the test sequences 02, 08 and 01.
On the highway sequence 01 the uncorrected estimates sink quadratically, as a constant pitch drift predicts, until they are \accKissKitOnePeakNone{} (KISS-ICP) and \accGenzKitOnePeakNone\,m (GenZ-ICP) too low; with LEVEL the largest error is \accKissKitOnePeakHost{} and \accGenzKitOnePeakHost\,m.
Sequences 02, 05 and 08 turn and close loops, so that the error gained in one direction is partly cancelled in the other and the improvement is smaller; with LEVEL an aligned height error of \kitLoopZHostMin{} to \kitLoopZHostMax\,m remains.
During the first 22\,s of sequence 08 the reference height rises by about 17\,m, which none of the six pipelines of this paper reproduces; this indicates an error in the reference poses, and the curves start after it.

\subsection{Odometry Results on Odyssey}
\label{sec:odyres}

\begin{table*}[t]
\centering
\caption{Odyssey: Host Odometry Without (Off) and With (On) LEVEL at the Host Value Calibrated on Theater1}
\label{tab:odyssey}
\footnotesize
\setlength{\tabcolsep}{2.5pt}
\fittext{\begin{tabular}{@{}lr@{\hspace{11pt}}rr@{\hspace{11pt}}rr@{\hspace{11pt}}rr@{\hspace{11pt}}rr@{\hspace{11pt}}rr@{\hspace{20pt}}rr@{\hspace{11pt}}rr@{\hspace{11pt}}rr@{\hspace{11pt}}rr@{\hspace{11pt}}rr@{}}
\toprule
 & & \multicolumn{10}{c@{\hspace{20pt}}}{KISS-ICP} & \multicolumn{10}{c@{}}{GenZ-ICP} \\
\cmidrule(r{20pt}){3-12}\cmidrule{13-22}
 & & \multicolumn{2}{c@{\hspace{11pt}}}{ATE} & \multicolumn{2}{c@{\hspace{11pt}}}{align.} & \multicolumn{2}{c@{\hspace{11pt}}}{acc.} & \multicolumn{2}{c@{\hspace{11pt}}}{drift} & \multicolumn{2}{c@{\hspace{20pt}}}{local} & \multicolumn{2}{c@{\hspace{11pt}}}{ATE} & \multicolumn{2}{c@{\hspace{11pt}}}{align.} & \multicolumn{2}{c@{\hspace{11pt}}}{acc.} & \multicolumn{2}{c@{\hspace{11pt}}}{drift} & \multicolumn{2}{c@{}}{local} \\
Sequence & km & off & on & off & on & off & on & off & on & off & on & off & on & off & on & off & on & off & on & off & on \\
\midrule
Theater1$^\dagger$ & 2.5 & 8.27 & 0.63 & 8.24 & 0.17 & 43.4 & 0.74 & $+$3.04 & $+$0.01 & 3.1 & 3.0 & 9.24 & 1.03 & 9.18 & 0.33 & 50.3 & 1.24 & $+$3.43 & $+$0.02 & 3.5 & 3.5 \\
\midrule
Theater2 & 2.7 & 10.6 & 0.91 & 10.6 & 0.15 & 49.4 & 1.97 & $+$3.07 & $+$0.03 & 3.0 & 2.8 & 11.6 & 1.34 & 11.5 & 0.51 & 55.7 & 0.84 & $+$3.39 & $-$0.04 & 3.2 & 3.2 \\
Theater3 & 2.5 & 8.13 & 1.33 & 8.03 & 0.14 & 43.0 & 0.94 & $+$2.92 & $-$0.05 & 3.4 & 3.2 & 8.80 & 1.65 & 8.63 & 0.51 & 48.7 & 0.67 & $+$3.31 & $-$0.02 & 3.8 & 3.8 \\
\addlinespace[2pt]
Beltway1 & 1.8 & 1.97 & 0.45 & 1.94 & 0.20 & 13.1 & 1.99 & $+$2.85 & $-$0.01 & 4.5 & 4.4 & 2.21 & 0.53 & 2.18 & 0.20 & 14.5 & 1.59 & $+$3.41 & $+$0.24 & 4.7 & 4.9 \\
Beltway2 & 1.7 & 1.79 & 0.35 & 1.76 & 0.05 & 13.4 & 1.17 & $+$2.86 & $+$0.02 & 4.3 & 4.0 & 2.10 & 0.59 & 2.04 & 0.15 & 15.3 & 0.53 & $+$3.44 & $+$0.24 & 4.0 & 3.7 \\
Beltway3 & 1.7 & 1.88 & 0.33 & 1.86 & 0.08 & 14.6 & 1.06 & $+$2.94 & $+$0.02 & 4.1 & 3.8 & 2.17 & 0.45 & 2.13 & 0.15 & 16.7 & 0.97 & $+$3.55 & $+$0.25 & 4.3 & 4.0 \\
\addlinespace[2pt]
InnerCity1 & 1.3 & 1.49 & 0.30 & 1.45 & 0.10 & 12.8 & 0.80 & $+$2.79 & $-$0.33 & 4.0 & 3.5 & 1.62 & 0.32 & 1.59 & 0.22 & 14.2 & 1.99 & $+$3.14 & $-$0.50 & 3.2 & 2.7 \\
InnerCity2 & 1.2 & 1.42 & 0.28 & 1.39 & 0.04 & 7.91 & 2.47 & $+$2.57 & $-$0.36 & 3.6 & 3.1 & 1.48 & 0.26 & 1.46 & 0.14 & 9.20 & 2.03 & $+$2.93 & $-$0.43 & 3.2 & 2.7 \\
InnerCity3 & 1.3 & 1.49 & 0.33 & 1.44 & 0.04 & 9.22 & 0.48 & $+$2.88 & $-$0.37 & 3.4 & 3.1 & 1.58 & 0.31 & 1.55 & 0.16 & 10.4 & 1.62 & $+$3.10 & $-$0.73 & 3.2 & 2.8 \\
\addlinespace[2pt]
Marketplace1 & 1.1 & 0.36 & 0.23 & 0.31 & 0.12 & 2.22 & 0.37 & $+$3.41 & $+$0.51 & 4.9 & 4.7 & 0.29 & 0.28 & 0.21 & 0.17 & 1.78 & 0.57 & $+$3.15 & $-$0.06 & 4.6 & 4.4 \\
Marketplace2 & 1.0 & 0.31 & 0.25 & 0.22 & 0.09 & 1.74 & 0.17 & $+$3.14 & $+$0.19 & 4.5 & 4.4 & 0.29 & 0.25 & 0.20 & 0.13 & 1.66 & 0.61 & $+$3.05 & $-$0.22 & 4.2 & 4.4 \\
Marketplace3 & 0.9 & 0.38 & 0.31 & 0.34 & 0.26 & 1.88 & 0.39 & $+$3.33 & $+$0.35 & 3.4 & 3.0 & 0.28 & 0.22 & 0.24 & 0.15 & 1.79 & 0.42 & $+$3.07 & $-$0.16 & 3.2 & 3.3 \\
\addlinespace[2pt]
Suburb1 & 4.5 & 11.7 & 8.37 & 10.9 & 0.52 & 186 & 3.25 & $+$3.28 & $+$0.04 & 3.2 & 3.0 & 11.3 & 6.28 & 10.8 & 0.98 & 200 & 1.89 & $+$3.36 & $-$0.15 & 3.2 & 2.9 \\
Suburb2 & 4.6 & 12.5 & 9.11 & 11.7 & 0.59 & 186 & 8.34 & $+$3.20 & $-$0.01 & 3.2 & 2.9 & 12.7 & 7.00 & 12.2 & 1.16 & 209 & 4.46 & $+$3.34 & $-$0.19 & 3.2 & 2.8 \\
Suburb3 & 4.8 & 13.4 & 9.65 & 12.7 & 0.68 & 191 & 15.4 & $+$3.14 & $-$0.03 & 3.1 & 2.8 & 13.1 & 7.27 & 12.8 & 1.21 & 216 & 5.47 & $+$3.26 & $-$0.14 & 3.1 & 2.7 \\
\addlinespace[2pt]
CountryRoad1 & 8.8 & 24.3 & 18.1 & 16.6 & 3.69 & 133 & 6.61 & $+$3.28 & $+$0.14 & 3.4 & 3.2 & 32.4 & 28.5 & 19.7 & 6.46 & 151 & 14.7 & $+$3.74 & $+$0.49 & 3.9 & 3.7 \\
CountryRoad2 & 8.8 & 27.8 & 21.8 & 19.1 & 5.64 & 148 & 8.23 & $+$3.49 & $+$0.26 & 3.4 & 3.2 & 38.9 & 32.8 & 23.5 & 6.77 & 166 & 19.0 & $+$3.94 & $+$0.60 & 3.8 & 3.6 \\
CountryRoad3 & 8.8 & 28.5 & 20.1 & 22.7 & 7.32 & 153 & 13.4 & $+$3.63 & $+$0.30 & 3.3 & 3.1 & 41.6 & 33.6 & 26.6 & 6.51 & 172 & 25.2 & $+$4.12 & $+$0.66 & 3.8 & 3.6 \\
\addlinespace[2pt]
Highway1 & 12.1 & 111 & 75.8 & 102 & 11.3 & 903 & 112 & $+$2.81 & $-$0.21 & 3.5 & 3.4 & 135 & 75.1 & 125 & 2.25 & 1108 & 32.1 & $+$3.42 & $+$0.09 & 3.3 & 3.1 \\
Highway2 & 12.1 & 113 & 83.5 & 100 & 11.5 & 884 & 111 & $+$2.73 & $-$0.21 & 3.7 & 3.6 & 204 & 73.7 & 127 & 3.86 & 1175 & 10.5 & $+$3.33 & $+$0.05 & 3.8 & 3.6 \\
Highway3 & 12.1 & 104 & 67.4 & 93.8 & 13.8 & 796 & 128 & $+$2.57 & $-$0.29 & 3.4 & 3.4 & 135 & 35.9 & 119 & 1.58 & 1031 & 34.4 & $+$3.19 & $+$0.03 & 3.4 & 3.2 \\
\addlinespace[2pt]
HighwayTunnel1 & 19.4 & 275 & 68.1 & 114 & 7.93 & 1573 & 79.1 & $+$3.04 & $-$0.12 & 3.8 & 3.9 & 408 & 153 & 119 & 9.31 & 1603 & 169 & $+$3.49 & $+$0.02 & 4.5 & 5.1 \\
HighwayTunnel2 & 19.4 & 242 & 63.8 & 108 & 11.5 & 1440 & 104 & $+$2.79 & $-$0.22 & 4.0 & 4.1 & 376 & 142 & 115 & 8.74 & 1534 & 124 & $+$3.28 & $-$0.01 & 4.6 & 5.2 \\
HighwayTunnel3 & 19.4 & 280 & 59.9 & 119 & 7.75 & 1711 & 68.6 & $+$3.14 & $-$0.07 & 4.0 & 4.1 & 424 & 156 & 122 & 9.09 & 1733 & 131 & $+$3.54 & $+$0.04 & 4.7 & 5.4 \\
\addlinespace[2pt]
ParkingGarage1$^\ddagger$ & 0.6 & 0.12 & 0.10 & 0.09 & 0.07 & 0.37 & 0.27 & $+$12.46 & $+$8.90 & 7.3 & 7.0 & 0.12 & 0.10 & 0.08 & 0.07 & 0.46 & 0.27 & $+$11.38 & $+$7.70 & 5.9 & 6.1 \\
ParkingGarage2$^\ddagger$ & 0.6 & 0.19 & 0.18 & 0.08 & 0.08 & 0.14 & 0.11 & $+$10.88 & $+$8.78 & 8.4 & 8.3 & 0.18 & 0.18 & 0.07 & 0.08 & 0.13 & 0.11 & $+$10.39 & $+$6.97 & 7.9 & 7.9 \\
ParkingGarage3$^\ddagger$ & 0.6 & 0.15 & 0.14 & 0.06 & 0.07 & 0.36 & 0.51 & $+$15.17 & $+$11.46 & 8.0 & 7.7 & 0.14 & 0.14 & 0.06 & 0.07 & 0.21 & 0.39 & $+$13.82 & $+$10.47 & 6.1 & 6.7 \\
\addlinespace[2pt]
UndergroundCarPark1 & 0.3 & 0.08 & 0.08 & 0.05 & 0.04 & 0.29 & 0.16 & $+$4.61 & $+$0.37 & 5.5 & 5.2 & 0.08 & 0.08 & 0.06 & 0.05 & 0.28 & 0.16 & $+$3.80 & $-$0.58 & 4.8 & 4.4 \\
UndergroundCarPark2 & 0.3 & 0.11 & 0.10 & 0.05 & 0.05 & 0.25 & 0.12 & $+$4.07 & $-$0.50 & 5.9 & 5.7 & 0.11 & 0.10 & 0.07 & 0.06 & 0.25 & 0.15 & $+$3.27 & $-$1.64 & 4.4 & 4.0 \\
UndergroundCarPark3 & 0.3 & 0.08 & 0.08 & 0.02 & 0.04 & 0.13 & 0.07 & $+$2.07 & $-$1.76 & 5.0 & 4.9 & 0.07 & 0.08 & 0.04 & 0.04 & 0.18 & 0.09 & $+$1.92 & $-$2.41 & 4.4 & 4.1 \\
\addlinespace[2pt]
Tunnel1$^\ddagger$ & 0.4 & 31.7 & 29.0 & 0.33 & 0.25 & 1.43 & 0.51 & $+$3.42 & $+$0.71 & 992.6 & 908.2 & 2.15 & 3.17 & 0.14 & 0.04 & 1.65 & 0.06 & $+$3.11 & $-$0.27 & 11.5 & 29.2 \\
Tunnel2$^\ddagger$ & 0.4 & 0.64 & 1.77 & 0.17 & 0.02 & 2.35 & 0.07 & $+$2.66 & $-$0.43 & 34.5 & 40.5 & 2.56 & 2.88 & 0.17 & 0.02 & 2.09 & 0.18 & $+$2.90 & $-$0.52 & 12.7 & 9.6 \\
Tunnel3$^\ddagger$ & 0.4 & 1.14 & 1.45 & 0.14 & 0.04 & 1.95 & 0.14 & $+$3.00 & $-$0.70 & 22.0 & 15.5 & 0.18 & 0.14 & 0.13 & 0.04 & 1.69 & 0.30 & $+$2.89 & $-$0.46 & 10.7 & 11.5 \\
\midrule
Mean (26 test seq.) &  & 49.0 & 19.7 & 29.2 & 3.21 & 326 & 25.7 & 3.10 & 0.26 & 3.9 & 3.7 & 71.7 & 29.1 & 33.2 & 2.33 & 365 & 22.5 & 3.33 & 0.38 & 3.9 & 3.7 \\
\bottomrule
\end{tabular}
}

\smallskip
{\scriptsize Align., acc.: aligned and accumulated height error (Sec.~\ref{sec:setup}) in m. ATE in m, signed pitch drift rate in \dpk, local error in cm. $^\dagger$Calibration sequence. $^\ddagger$Not in the means (Tunnel: degenerate registration; ParkingGarage: drift of another origin, see text). Means are over the \odyNtest{} test sequences, with absolute values for the drift.}
\end{table*}

To our knowledge, no correction has been published for this sensor.
Table~\ref{tab:odyssey} shows that both hosts require one as much as on KITTI.
Without it the pitch drifts by \odyKissTiltNone{} and \odyGenzTiltNone\,\dpk{} on average, and the aligned height error reaches 100\,m on the long sequences.
With LEVEL the mean drift of KISS-ICP is \odyKissTiltHost\,\dpk, its aligned height error falls from \odyKissZNone{} to \odyKissZHost\,m and its ATE from \odyKissAteNone{} to \odyKissAteHost\,m; for GenZ-ICP the drift is \odyGenzTiltHost\,\dpk, the aligned height error falls from \odyGenzZNone{} to \odyGenzZHost\,m and the ATE from \odyGenzAteNone{} to \odyGenzAteHost\,m.
The mean accumulated height error, dominated by the Highway and HighwayTunnel routes of 12 to 19\,km, falls from \accKissOdyMeanNone{} to \accKissOdyMeanHost\,m for KISS-ICP and from \accGenzOdyMeanNone{} to \accGenzOdyMeanHost\,m for GenZ-ICP; it decreases on all \odyNtest{} test sequences for both hosts.
Drift and aligned height error improve on \odyKissWinsTilt{} and \odyKissWinsZ{} of the \odyNtest{} test sequences for KISS-ICP and on \odyGenzWinsTilt{} and \odyGenzWinsZ{} for GenZ-ICP, the ATE on \odyKissWinsAte{} and \odyGenzWinsAte.
The only sequence on which drift, aligned height error or ATE deteriorates is the 0.3\,km UndergroundCarPark3, by at most 2\,cm in height and ATE; there and on UndergroundCarPark2, GenZ-ICP is overcorrected to $-2.4$ and $-1.6$\,\dpk, a rate measured over too short a distance to produce a visible height error.
The \odyNnew{} test sequences that played no part in the development of the method confirm the results on the six that did (Sec.~\ref{sec:setup}): on sequences of 1\,km or more, the mean drift is \batchLongKissSecond{} against \batchLongKissFirst\,\dpk{} for KISS-ICP and \batchLongGenzSecond{} against \batchLongGenzFirst\,\dpk{} for GenZ-ICP.
Five of the \odyNnew{} sequences are shorter than 1\,km, so that a small pitch error amounts to a large rate; including them, the mean drift of this group is \batchKissSecondTilt{} and \batchGenzSecondTilt\,\dpk, and its aligned height error falls from \batchKissSecondZNone{} to \batchKissSecondZHost\,m and from \batchGenzSecondZNone{} to \batchGenzSecondZHost\,m.
The local error changes little, from \odyKissSegNone{} to \odyKissSegHost\,cm for both hosts.

The other five panels of Fig.~\ref{fig:heights} show the error accumulated along the longer suffix-1 test sequences.
Without correction both hosts sink below the reference in the same way, GenZ-ICP by up to \accGenzMoreMax\,\% more than KISS-ICP.
On Highway1 the error reaches \accKissHighwayPeakNone{} and \accGenzHighwayPeakNone\,m; with LEVEL it reaches \accKissHighwayPeakHost\,m for KISS-ICP, which is slightly overcorrected there and ends too high, and \accGenzHighwayPeakHost\,m for GenZ-ICP.
On the 19\,km HighwayTunnel1, the longest route, it reaches \accKissHtPeakNone{} and \accGenzHtPeakNone\,m without and \accKissHtPeakHost{} and \accGenzHtPeakHost\,m with LEVEL; on Suburb1 (Fig.~\ref{fig:teaser}) the largest error falls from \accKissSuburbPeakNone{} to \accKissSuburbPeakHost\,m and from \accGenzSuburbPeakNone{} to \accGenzSuburbPeakHost\,m.
CountryRoad1 returns along its outward route, so that most of the error cancels on the way back; at the turning point the uncorrected estimates are \accKissCountryPeakNone{} and \accGenzCountryPeakNone\,m too low, with LEVEL the largest error is \accKissCountryPeakHost{} and \accGenzCountryPeakHost\,m.
The step of about 1\,m at 0.36\,km on Beltway1 is contained in the reference.
On Marketplace1 and UndergroundCarPark1, 1.1 and 0.3\,km long, the aligned height error is at most \odyShortZMax\,m with or without the correction.

The ParkingGarage recordings contain a drift that the offset does not explain.
KISS-ICP drifts there by \pgKissTiltNone\,\dpk{} without and by \pgKissTiltHost\,\dpk{} with the correction, GenZ-ICP by \pgGenzTiltNone{} and \pgGenzTiltHost\,\dpk.
The correction changes the drift by \pgKissShift{} and \pgGenzShift\,\dpk, close to the \pgKissPred{} and \pgGenzPred\,\dpk{} that the drift law predicts, so it removes its share here as well, and the remainder has another origin; the drift-zero of ParkingGarage1 would be \pgKissZero$\dgr$ for KISS-ICP.
Because the vehicle keeps turning and returns to its start, this drift does not build up into a height error: over all runs the aligned error stays below 0.1\,m and the accumulated one reaches at most \pgAccMax\,m, although on ParkingGarage3 it is larger with the correction (KISS-ICP \pgAccThreeKissNone{} to \pgAccThreeKissHost\,m, GenZ-ICP \pgAccThreeGenzNone{} to \pgAccThreeGenzHost\,m).
Including these recordings, the mean drift over the \odyNall{} test sequences falls from \odyAllKissTiltNone{} to \odyAllKissTiltHost\,\dpk{} for KISS-ICP and from \odyAllGenzTiltNone{} to \odyAllGenzTiltHost\,\dpk{} for GenZ-ICP; the other means in Table~\ref{tab:odyssey} change by at most \odyAllOtherChange\,\%.

The correction does not act on yaw (KISS-ICP on Highway1: $-0.56$\,\dpk{} before and after), and the error that remains on the long sequences is horizontal.
After a planar alignment of the horizontal coordinates, this error of KISS-ICP falls from \hKissHtNone{} to \hKissHtHost\,m on the HighwayTunnel recordings but rises from \hKissHwyNone{} to \hKissHwyHost\,m on the Highway recordings; the uncorrected estimates end up pitched by more than $30\dgr$, which distorts their horizontal projection in a route-dependent way.

\subsection{Odometry Results on Boreas-RT}
\label{sec:borres}

\begin{table*}[t]
\centering
\caption{Boreas-RT: Host Odometry Without Correction, With the Sensor Value and With the Host Value Calibrated on 2024-12-03-13-13}
\label{tab:boreas}
\footnotesize
\setlength{\tabcolsep}{3pt}
\fittext{\begin{tabular}{@{}llr@{\hspace{14pt}}rrr@{\hspace{14pt}}rrr@{\hspace{14pt}}rrr@{\hspace{14pt}}rrr@{\hspace{14pt}}rrr@{}}
\toprule
 & & & \multicolumn{3}{c@{\hspace{14pt}}}{drift ($^\circ$/km)} & \multicolumn{3}{c@{\hspace{14pt}}}{align. (m)} & \multicolumn{3}{c@{\hspace{14pt}}}{acc. (m)} & \multicolumn{3}{c@{\hspace{14pt}}}{ATE (m)} & \multicolumn{3}{c@{}}{local (cm)} \\
\cmidrule(r{14pt}){4-6}\cmidrule(r{14pt}){7-9}\cmidrule(r{14pt}){10-12}\cmidrule(r{14pt}){13-15}\cmidrule{16-18}
Host & Sequence & km & off & $\delta_\mathrm{s}$ & $\delta_\mathrm{h}$ & off & $\delta_\mathrm{s}$ & $\delta_\mathrm{h}$ & off & $\delta_\mathrm{s}$ & $\delta_\mathrm{h}$ & off & $\delta_\mathrm{s}$ & $\delta_\mathrm{h}$ & off & $\delta_\mathrm{s}$ & $\delta_\mathrm{h}$ \\
\midrule
KISS-ICP & 2024-12-03-13-13$^\dagger$ & 9.5 & $+$1.21 & $+$0.47 & $+$0.05 & 16.3 & 6.18 & 1.21 & 187 & 70.2 & 6.81 & 18.5 & 11.3 & 9.76 & 1.8 & 1.8 & 1.8 \\
 & 2024-12-04-11-45 & 11.1 & $+$1.21 & $+$0.42 & $-$0.03 & 18.1 & 7.52 & 2.71 & 154 & 62.3 & 13.2 & 65.6 & 64.7 & 62.7 & 2.5 & 2.6 & 2.5 \\
\midrule
GenZ-ICP & 2024-12-03-13-13$^\dagger$ & 9.5 & $+$1.16 & $+$0.41 & $+$0.04 & 15.7 & 5.46 & 1.56 & 175 & 56.8 & 9.19 & 21.5 & 17.3 & 17.3 & 2.1 & 2.0 & 2.0 \\
 & 2024-12-04-11-45 & 11.1 & $+$1.07 & $+$0.29 & $-$0.11 & 13.8 & 4.39 & 4.54 & 131 & 42.4 & 7.07 & 78.4 & 73.4 & 71.9 & 2.4 & 2.3 & 2.3 \\
\bottomrule
\end{tabular}
}

\smallskip
{\scriptsize Align., acc.: aligned and accumulated height error (Sec.~\ref{sec:setup}). Signed pitch drift rate; local error as for Odyssey. $^\dagger$Calibration sequence. Sensor value from the window \borWinLo--\borWinHi\,m (Sec.~\ref{sec:coneres}).}
\end{table*}

\begin{figure*}[t]
\centering
\includegraphics[width=\textwidth]{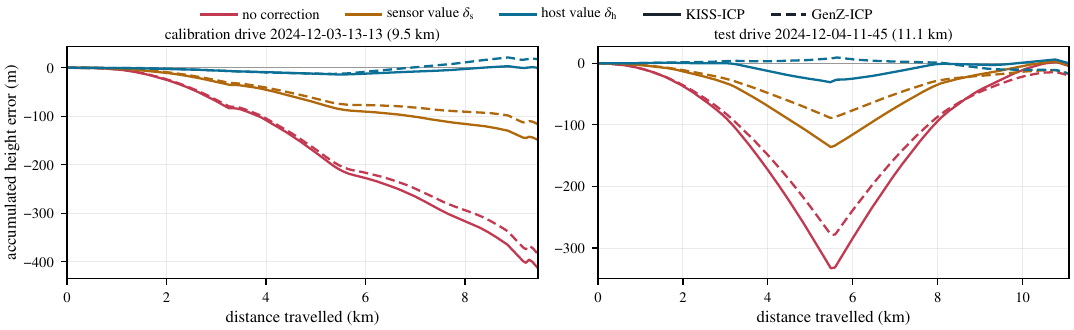}
\caption{Boreas-RT: accumulated height error \eqref{eq:start} along the calibration and the test drive, without correction, with the sensor value and with the host value.}
\label{fig:boreas}
\end{figure*}

Table~\ref{tab:boreas} and Fig.~\ref{fig:boreas} show that the correction transfers to a third sensor, the Alpha Prime of Boreas-RT.
Without correction, KISS-ICP and GenZ-ICP drift by \borKissTestTiltNone{} and \borGenzTestTiltNone\,\dpk{} on the test drive, less than half the rate on Odyssey, as expected from the smaller offset and gain.
The sensor value, which needs no reference, reduces the drift to \borKissTestTiltSens{} and \borGenzTestTiltSens\,\dpk{} and the aligned height error from \borKissTestZNone{} to \borKissTestZSens\,m and from \borGenzTestZNone{} to \borGenzTestZSens\,m.
With the host values calibrated on the other drive, the drift falls to \borKissTestTiltHost{} and \borGenzTestTiltHost\,\dpk{} and the aligned height error to \borKissTestZHost{} and \borGenzTestZHost\,m.
The accumulated height error on the test drive falls from \accKissBorRmsNone{} and \accGenzBorRmsNone\,m to \accKissBorRmsSens{} and \accGenzBorRmsSens\,m with the sensor value and to \accKissBorRmsHost{} and \accGenzBorRmsHost\,m with the host values; the drive returns along its outward route, so that $e_i$ peaks at the turning point.
For GenZ-ICP the comparison between the two values depends on the evaluation: the aligned height error is slightly lower with the sensor value, the accumulated one is lower with the host value.
GenZ-ICP is slightly overcorrected: its drift-zero on the test drive, \borGenzTestZero$\dgr$ from the runs without correction and at the sensor value, lies $0.009\dgr$ below that of the calibration drive, within the route dependence of about $0.01\dgr$ found on KITTI and Odyssey (Sec.~\ref{sec:hostres}); for KISS-ICP the two differ by less than $0.005\dgr$ (\borKissTestZero$\dgr$).
The ATE changes less (KISS-ICP \borKissTestAteNone{} and \borKissTestAteHost\,m, GenZ-ICP \borGenzTestAteNone{} and \borGenzTestAteHost\,m): on these drives it is dominated by a horizontal error from yaw drift, which the correction does not affect.
The local error is unchanged.

\subsection{Other Odometry Pipelines}
\label{sec:others}

\begin{figure}[t]
\centering
\includegraphics[width=\columnwidth]{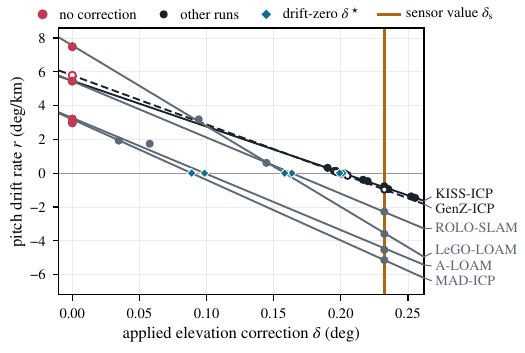}
\caption{Pitch drift rate on KITTI~00 against the applied correction for all six pipelines. Circles: runs (those of each calibration; for KISS-ICP and GenZ-ICP also the further runs of Sec.~\ref{sec:hostres}). Sloped lines: linear fits; diamonds: their zero crossings. Vertical line: sensor value. All six follow the drift law, with different gains and drift-zeros.}
\label{fig:hostlaw}
\end{figure}

\begin{table}[t]
\centering
\caption{All Hosts on KITTI, Without (Off) and With (On) the Correction}
\label{tab:allhosts}
\footnotesize
\setlength{\tabcolsep}{3pt}
\fitcol{\begin{tabular}{@{}lcc@{\hspace{8pt}}rr@{\hspace{8pt}}rr@{\hspace{8pt}}rr@{\hspace{8pt}}rr@{}}
\toprule
 & & & \multicolumn{2}{c@{\hspace{8pt}}}{drift ($^\circ$/km)} & \multicolumn{2}{c@{\hspace{8pt}}}{align. (m)} & \multicolumn{2}{c@{\hspace{8pt}}}{acc. (m)} & \multicolumn{2}{c@{}}{ATE (m)} \\
\cmidrule(r{8pt}){4-5}\cmidrule(r{8pt}){6-7}\cmidrule(r{8pt}){8-9}\cmidrule{10-11}
Host & $\delta_\mathrm{h}$ & $\kappa$ & off & on & off & on & off & on & off & on \\
\midrule
KISS-ICP & 0.202 & 26 & 5.31 & 0.21 & 3.54 & 0.98 & 19.3 & 2.80 & 4.02 & 1.80 \\
GenZ-ICP & 0.200 & 27 & 5.39 & 0.27 & 3.45 & 0.77 & 18.9 & 1.97 & 3.82 & 1.45 \\
\midrule
MAD-ICP & 0.088 & 33 & 3.09 & 0.70 & 2.80 & 1.62 & 14.9 & 6.42 & 3.64 & 2.68 \\
A-LOAM & 0.106 & 29 & 3.51 & 0.78 & 3.63 & 2.26 & 14.8 & 5.86 & 14.8 & 13.6 \\
LeGO-LOAM & 0.159 & 44 & 6.30 & 0.94 & 4.76 & 2.75 & 13.2 & 7.18 & 33.1 & 31.2 \\
ROLO-SLAM & 0.163 & 32 & 5.15 & 0.40 & 3.43 & 0.83 & 17.7 & 1.59 & 4.27 & 2.13 \\
\bottomrule
\end{tabular}
}

\smallskip
{\scriptsize $\dhost$: host value in degrees, calibrated on sequence 00. $\kappa$: gain in \dpk{} per degree, mean over sequences. Align., acc.: aligned and accumulated height error (Sec.~\ref{sec:setup}). Means over the ten test sequences, absolute values for the pitch drift.}
\end{table}

The effect is not specific to the KISS-ICP family.
The KITTI protocol was applied to four pipelines of different design, each with its published parameters:
MAD-ICP \cite{ferrari2024mad}, which matches scans against kd-trees of key frames with a point-to-plane error;
A-LOAM, the open-source implementation of LOAM \cite{zhang2014loam} with edge and plane features and a separate mapping thread;
LeGO-LOAM \cite{shan2018lego}, which segments the ground and estimates height, roll and pitch from it;
and ROLO-SLAM \cite{wang2025rolo}, which was designed against vertical drift and decouples rotation from translation, here without loop closure and prior factors so that it runs as odometry like the other hosts.
A-LOAM, LeGO-LOAM and ROLO-SLAM run as ROS nodes behind the LEVEL node, which keeps the fields they need (intensity, ring).
Each host value was calibrated with two runs on sequence 00; since the gains of these hosts were not known in advance, the second step used the measured slope $\hat\kappa$ (Sec.~\ref{sec:host}).

Fig.~\ref{fig:hostlaw} shows the runs on sequence 00 for all six pipelines.
They follow straight lines with gains of \hostlawKappaMin{} to \hostlawKappaMax\,\dpk{} per degree, which cross zero between \hostlawZeroMin$\dgr$ and \hostlawZeroMax$\dgr$; A-LOAM deviates most from its line, by up to \hostlawDevMax\,\dpk.
Wider sweeps with MAD-ICP give gains of \kapMadKit{} on KITTI~05 and \kapMadOdy{} on Odyssey Theater1, where its drift-zero is $0.080\dgr$, below the sensor value.

Table~\ref{tab:allhosts} summarises all hosts.
The four further pipelines behave like KISS-ICP and GenZ-ICP: on uncorrected scans they drift in pitch by \cmpTiltNoneMin{} to \cmpTiltNoneMax\,\dpk{} on average, and with their host values by \allMadTiltHost{} (MAD-ICP), \allAloamTiltHost{} (A-LOAM), \allLegoTiltHost{} (LeGO-LOAM) and \allRoloTiltHost\,\dpk{} (ROLO-SLAM).
The two methods built to limit vertical drift are not immune: LeGO-LOAM fits its ground plane to the cone and has the largest gain of all hosts, and ROLO-SLAM drifts as much as the others without the correction.
Their host values, \cmpDeltaMin$\dgr$ to \cmpDeltaMax$\dgr$, lie well below those of KISS-ICP and GenZ-ICP, so the value a pipeline needs depends strongly on its design and must be calibrated per host.
The literature constant therefore does not suit every pipeline: the KITTI loader of MAD-ICP also applies $0.205\dgr$ (disabled in our runs), but on sequence 05 this host drifts by \madFiveTiltTwo\,\dpk{} at $0.2\dgr$, against \madFiveTiltNone\,\dpk{} without correction, and over the ten test sequences the linear fits predict a mean absolute drift of \madRefPred\,\dpk{} at $0.205\dgr$, against \allMadTiltNone\,\dpk{} without correction.

For the four further scan-to-map pipelines the aligned height error follows the drift rate less closely than for KISS-ICP and GenZ-ICP.
On the highway sequence 01 the correction reduces the aligned height error of ROLO-SLAM from \sqRoloKitOneZNone{} to \sqRoloKitOneZHost\,m and about halves it for MAD-ICP (\sqMadKitOneZNone{} to \sqMadKitOneZHost\,m), A-LOAM (\sqAloamKitOneZNone{} to \sqAloamKitOneZHost\,m) and LeGO-LOAM (\sqLegoKitOneZNone{} to \sqLegoKitOneZHost\,m); MAD-ICP and A-LOAM keep a drift of \sqMadKitOneTiltHost{} and \sqAloamKitOneTiltHost\,\dpk{} on this sequence, whose drift-zero is the highest also for KISS-ICP (Fig.~\ref{fig:zeros}).
The accumulated error on this sequence falls from \accRoloKitOneNone{} to \accRoloKitOneHost\,m for ROLO-SLAM but remains at \accMadKitOneHost{} (MAD-ICP), \accAloamKitOneHost{} (A-LOAM) and \accLegoKitOneHost\,m (LeGO-LOAM), which dominates the means of these three hosts in Table~\ref{tab:allhosts}.
On the loop sequences 02, 05 and 08 the aligned height error changes less, for A-LOAM hardly at all, although the drift rate of every pipeline falls there as well: it is dominated by errors that do not come from a constant pitch drift.
Over the ten test sequences the aligned height error falls on \allMadWinsZ{} (MAD-ICP), \allAloamWinsZ{} (A-LOAM), \allLegoWinsZ{} (LeGO-LOAM) and \allRoloWinsZ{} (ROLO-SLAM), the accumulated one on \allMadWinsAcc, \allAloamWinsAcc, \allLegoWinsAcc{} and \allRoloWinsAcc.
One sequence each, with a horizontal error that the correction hardly affects, dominates the mean ATE of A-LOAM (02, \ateAloamKitTwoNone{} and \ateAloamKitTwoHost\,m without and with the correction) and of LeGO-LOAM (01, \ateLegoKitOneNone{} and \ateLegoKitOneHost\,m); without it, the mean falls from \ateAloamRestNone{} to \ateAloamRestHost\,m and from \ateLegoRestNone{} to \ateLegoRestHost\,m.

\begin{figure*}[t]
\centering
\includegraphics[width=\textwidth]{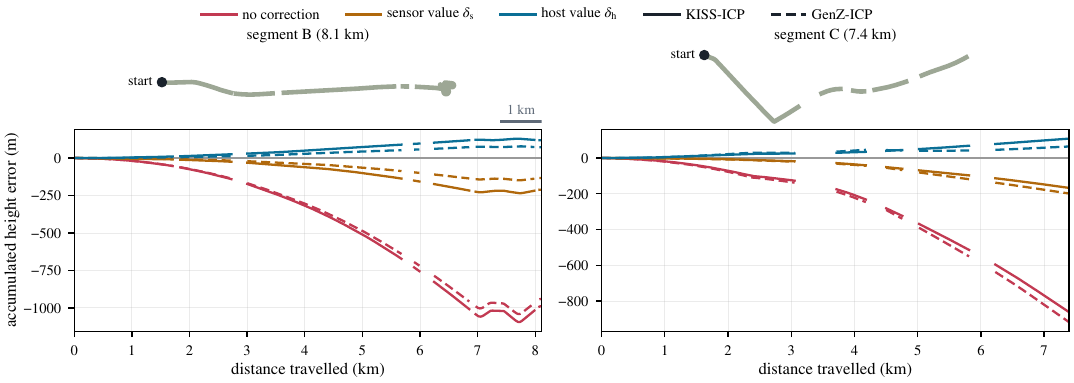}
\caption{Test vehicle. Top: RTK tracks of the two held-out segments at a common scale, each rotated so that its main direction is horizontal (gaps: no RTK fix). Bottom: accumulated height error \eqref{eq:start} along each segment, without correction, with the sensor value and with the host value of the column mode (B: 1024 columns; C: 2048 columns).}
\label{fig:own}
\end{figure*}

\subsection{Sensor Value Alone}
\label{sec:sensonly}

\begin{table}[t]
\centering
\caption{Mean Drift and Height Errors Without Correction, With the Sensor Value and With the Host Value}
\label{tab:sensor}
\footnotesize
\setlength{\tabcolsep}{2pt}
\fitcol{\begin{tabular}{@{}ll@{\hspace{7pt}}rrr@{\hspace{7pt}}rrr@{\hspace{7pt}}rrr@{}}
\toprule
 & & \multicolumn{3}{c@{\hspace{7pt}}}{drift ($^\circ$/km)} & \multicolumn{3}{c@{\hspace{7pt}}}{align. (m)} & \multicolumn{3}{c@{}}{acc. (m)} \\
\cmidrule(r{7pt}){3-5}\cmidrule(r{7pt}){6-8}\cmidrule{9-11}
Host & Test data & off & $\delta_\mathrm{s}$ & $\delta_\mathrm{h}$ & off & $\delta_\mathrm{s}$ & $\delta_\mathrm{h}$ & off & $\delta_\mathrm{s}$ & $\delta_\mathrm{h}$ \\
\midrule
KISS-ICP & KITTI (10) & 5.31 & 0.76 & 0.21 & 3.54 & 0.75 & 0.98 & 19.3 & 2.42 & 2.80 \\
GenZ-ICP & KITTI (10) & 5.39 & 0.94 & 0.27 & 3.45 & 0.55 & 0.77 & 18.9 & 2.83 & 1.97 \\
KISS-ICP & Odyssey (8) & 3.26 & 0.61 & 0.22 & 30.9 & 4.42 & 2.98 & 353 & 45.0 & 25.5 \\
GenZ-ICP & Odyssey (8) & 3.44 & 0.53 & 0.27 & 34.7 & 7.20 & 2.46 & 387 & 53.7 & 27.7 \\
KISS-ICP & Boreas-RT (1) & 1.21 & 0.42 & 0.03 & 18.1 & 7.52 & 2.71 & 154 & 62.3 & 13.2 \\
GenZ-ICP & Boreas-RT (1) & 1.07 & 0.29 & 0.11 & 13.8 & 4.39 & 4.54 & 131 & 42.4 & 7.07 \\
\bottomrule
\end{tabular}
}

\smallskip
{\scriptsize Means over the test sequences (number in parentheses; Odyssey: suffix-1 sequences except Tunnel1 and ParkingGarage1), absolute values for the pitch drift. Align., acc.: aligned and accumulated height error (Sec.~\ref{sec:setup}).}
\end{table}

Without a reference trajectory, only the sensor value $\dsens$ is available; Table~\ref{tab:sensor} quantifies how much of the improvement it achieves.
On KITTI the value of sequence 00 is $0.03\dgr$ above the host values, so the hosts are overcorrected, with a signed mean drift of \kitKissSignedSens{} and \kitGenzSignedSens\,\dpk.
Their mean aligned height error is nevertheless lower than with the host values (\kitKissZSens{} and \kitGenzZSens\,m against \kitKissZHost{} and \kitGenzZHost\,m); the difference comes from the highway sequence 01, whose drift-zero of about $0.23\dgr$ (Fig.~\ref{fig:zeros}) is close to the single-sequence value.
In the accumulated height error this advantage remains only for KISS-ICP (\accKissKitMeanSens{} against \accKissKitMeanHost\,m; GenZ-ICP \accGenzKitMeanSens{} against \accGenzKitMeanHost\,m).
The pooled value would leave \kitKissTiltPool{} and \kitGenzTiltPool\,\dpk, but it uses the test sequences.
On Odyssey, where it comes from Theater1 alone and the hosts sit $0.02\dgr$ above it, a drift of \sixKissTiltSens{} and \sixGenzTiltSens\,\dpk{} remains, and the sensor value gives \shareKissOdysseyZ\,\% and \shareGenzOdysseyZ\,\% of the reduction in aligned height error.
In this respect Theater1 is a favourable calibration sequence: its sensor value is the \coneOdyRank{} of the \coneOdyN{} single-sequence values (Sec.~\ref{sec:coneres}), and the fits of Sec.~\ref{sec:law} predict a mean drift of \conePredKissMin{} and \conePredGenzMin\,\dpk{} had the lowest one (\coneOdyMinSeq) been used, and of \conePredKissPool{} and \conePredGenzPool\,\dpk{} with the pooled value.

On Boreas-RT the sensor value of the moved window gives \borShareKiss\,\% of the reduction in aligned height error that the host value achieves for KISS-ICP; for GenZ-ICP, overcorrected by its host value on the test drive, the sensor value gives the lower aligned height error (Table~\ref{tab:sensor}).
The fixed-window value of $\borFixSens\dgr$, which fails three checks, makes both hosts worse than no correction (KISS-ICP \borFixKissTestTiltSens\,\dpk{} and \borFixKissTestZSens\,m on the test drive).
The checks thus flag the one sensor value that is harmful on its own, but they are conservative: the values in Table~\ref{tab:values} that miss a check still reduce the mean drift.

\subsection{Test-Vehicle Experiments}
\label{sec:own}

\begin{table}[t]
\centering
\caption{Test Vehicle: Results Without Correction, With the Sensor Value and With the Host Value}
\label{tab:own}
\footnotesize
\setlength{\tabcolsep}{2pt}
\fitcol{\begin{tabular}{@{}llr@{\hspace{7pt}}rrr@{\hspace{7pt}}rrr@{\hspace{7pt}}rrr@{}}
\toprule
 & & & \multicolumn{3}{c@{\hspace{7pt}}}{drift ($^\circ$/km)} & \multicolumn{3}{c@{\hspace{7pt}}}{align. (m)} & \multicolumn{3}{c@{}}{acc. (m)} \\
\cmidrule(r{7pt}){4-6}\cmidrule(r{7pt}){7-9}\cmidrule{10-12}
Host & Seg. & km & off & $\delta_\mathrm{s}$ & $\delta_\mathrm{h}$ & off & $\delta_\mathrm{s}$ & $\delta_\mathrm{h}$ & off & $\delta_\mathrm{s}$ & $\delta_\mathrm{h}$ \\
\midrule
KISS-ICP & A$^\dagger$ & 3.5 & $+$2.86 & $+$0.86 & $-$0.05 & 11.8 & 3.53 & 0.30 & 72.7 & 23.3 & 2.01 \\
 & B & 8.1 & $+$2.83 & $+$0.74 & $-$0.15 & 64.3 & 19.9 & 4.20 & 636 & 135 & 78.3 \\
 & C & 7.4 & $+$2.49 & $+$0.47 & $-$0.32 & 29.2 & 5.44 & 4.00 & 238 & 44.7 & 32.7 \\
 & mean &  & 2.66 & 0.60 & 0.24 & 46.8 & 12.7 & 4.10 & 437 & 89.7 & 55.5 \\
\midrule
GenZ-ICP & A$^\dagger$ & 3.5 & $+$2.67 & $+$0.55 & $+$0.01 & 11.0 & 2.23 & 0.25 & 64.5 & 13.8 & 1.09 \\
 & B & 8.1 & $+$2.65 & $+$0.45 & $-$0.12 & 64.5 & 13.1 & 3.67 & 605 & 85.0 & 47.1 \\
 & C & 7.4 & $+$2.73 & $+$0.64 & $+$0.04 & 31.2 & 7.04 & 2.98 & 254 & 53.5 & 24.4 \\
 & mean &  & 2.69 & 0.55 & 0.08 & 47.8 & 10.1 & 3.33 & 429 & 69.2 & 35.8 \\
\bottomrule
\end{tabular}
}

\smallskip
{\scriptsize Align., acc.: aligned and accumulated height error (Sec.~\ref{sec:setup}). Signed pitch drift rate from the RTK positions; means over absolute values. $^\dagger$Calibration segment of the 1024-column mode, not in the means; that of the 2048-column mode is not listed. Applied values as in Table~\ref{tab:values} (A, B: 1024 columns; C: 2048 columns).}
\end{table}

Our test vehicle evaluates both calibration values (Table~\ref{tab:values}) on a second Ouster unit.
Segment B is a later part of the calibration drive; segment C was recorded two days after the calibration of its mode, on another route.
Segment~A, on which the 1024-column values were calibrated, is listed for reference only: with the host values its drift is close to zero by construction, and it enters neither the means nor the ranges given below.
The \ownKmOut\,km of the calibration drive immediately before segment~B were evaluated as well but are not listed; there, the host values leave a drift of \ownKissTiltHostOut\,\dpk{} for KISS-ICP and \ownGenzTiltHostOut\,\dpk{} for GenZ-ICP.
An RTK fixed solution is available for \ownCovMin{} to \ownCovMax\,\% of the scans; the remaining scans are excluded from scoring.
RTK provides only the position of the antenna, so we do not report the ATE, and the vertical in the first LiDAR frame, which the accumulated height error requires, is taken from the LiDAR-aided inertial navigation solution of the vehicle.
Table~\ref{tab:own} and Fig.~\ref{fig:own} show the results.

Without correction the two hosts drift by \ownRngTiltNoneMin{} to \ownRngTiltNoneMax\,\dpk{} on the two test segments, and the accumulated height error reaches \ownAccPeakNoneMin{} to \ownAccPeakNoneMax\,m (Fig.~\ref{fig:own}).
The sensor value, which needs no reference, leaves \ownRngTiltSensMin{} to \ownRngTiltSensMax\,\dpk{} and an aligned height error of \ownRngZSensMin{} to \ownRngZSensMax\,m, against \ownRngZNoneMin{} to \ownRngZNoneMax\,m without correction.
With the host values the drift lies between \ownSignedHostMin{} and \ownSignedHostMax\,\dpk{} and the aligned height error between \ownRngZHostMin{} and \ownRngZHostMax\,m.
The largest accumulated error on a test segment is \ownAccPeakSensMin{} to \ownAccPeakSensMax\,m with the sensor value and \ownAccPeakHostMin{} to \ownAccPeakHostMax\,m with the host values.
Averaged over the two test segments, the host values reduce the drift from \ownKissTiltNone{} to \ownKissTiltHost\,\dpk{} for KISS-ICP and from \ownGenzTiltNone{} to \ownGenzTiltHost\,\dpk{} for GenZ-ICP, and the accumulated height error from \ownKissAccNone{} to \ownKissAccHost\,m and from \ownGenzAccNone{} to \ownGenzAccHost\,m.

The remaining drift reflects the route dependence of the drift-zero (Sec.~\ref{sec:hostres}).
A line through the three runs of each segment puts the drift-zero of KISS-ICP at \ownZeroKissB$\dgr$ on B and \ownZeroKissC$\dgr$ on C, at most \ownZeroDiffKissMax$\dgr$ from the calibrated values; the largest differences on the public data are \zeroDiffKissKit$\dgr$ (KITTI~01) and \zeroDiffKissOdy$\dgr$ (Marketplace1).
GenZ-ICP stays within \ownGenzHostAbsMax\,\dpk{} on both test segments; on segment C, however, a single pitch jump of \ownGenzStepC$\dgr$ compensates its drift, which is \ownGenzRateCNoStep\,\dpk{} without the jump according to the inertial navigation attitude.
Both drift-zeros of KISS-ICP lie below the calibrated values; two segments are too few to tell whether this difference is systematic.
On segment~C the host values lower the accumulated height error by factors of \ownKissAccRatioC{} and \ownGenzAccRatioC, against \ownKissAccRatioB{} and \ownGenzAccRatioB{} on segment~B; the correction thus remains effective on another day and route.

\subsection{Sensitivity to the Point Order}
Part of the shift between host value and sensor value comes from the host itself: the voxel filters of KISS-ICP keep the first point that falls into a cell, so the order in which the driver stores the points matters.
Replaying four sequences (Theater1, InnerCity1, KITTI~00 and 05) with the laser rings in reverse order shifts the drift-zero of KISS-ICP by $-0.023\dgr$ to $-0.041\dgr$, and a random order by $-0.013\dgr$ to $-0.025\dgr$, as much as the shifts in Table~\ref{tab:values}; reversing the order within each ring changes it by at most $0.003\dgr$.
With random order the drift-zero on Theater1 is $0.102\dgr$, next to the sensor value of $0.104\dgr$, but on the other three sequences it falls below the sensor value, so the point order is not the whole explanation.
The host value therefore belongs to the combination of sensor driver and host configuration and must be recalibrated when either changes.

\subsection{Limitations}
LEVEL suppresses the vertical drift; it does not eliminate it: the drift-zero varies between routes by about $0.01\dgr$, and a constant leaves 0.1 to 0.4\,\dpk{} on average and up to 0.7\,\dpk{} on single sequences of 1\,km or more; on 0.3\,km car-park routes the rate reaches 2.4\,\dpk{} without a measurable height error.
Left unaligned, this remainder still accumulates to a height error of \accKissHtPeakHost{} and \accGenzHtPeakHost\,m on the 19\,km HighwayTunnel1 (Fig.~\ref{fig:heights}).
Other sources of pitch drift, such as the one on the spiral ramps of ParkingGarage, are not addressed.
The ground cone needs several kilometres of varied roads, a view of the ground both ahead of and behind the vehicle, and enough lasers that reach the ground; on a sensor with large per-laser errors it identifies only their mean, on sensors with few low lasers its window moves outward, where road curvature weighs more, and on a sensor with fewer than 20 lasers on the ground within 60\,m it is not applicable.
The host value needs a reference trajectory and depends on the calibration route.
Yaw drift is unaffected and dominates the horizontal error on highways.
The full evaluation covers two closely related hosts on three public datasets and our test vehicle, all with spinning LiDARs on road vehicles, and the other four pipelines only on KITTI; LiDAR--inertial pipelines, non-spinning scan patterns and other platforms are not evaluated here, and the physical origin of the effective offset is open.
All six pipelines are scan-to-map methods, and the drift law is established only for these.
Parts of the method were developed on the data used here: the checks and their limits on KITTI and seven Odyssey sequences, the window rule on Boreas-RT; the ParkingGarage recordings were left out of the means with knowledge of their results (Sec.~\ref{sec:odyres} gives both versions).

\section{Conclusion}
The constant that LiDAR odometry pipelines apply to KITTI scans compensates an effective elevation offset common to all beams of a spinning LiDAR, which behaves as an intrinsic calibration error and is not specific to that sensor: the 128-beam Ouster of Odyssey shows the same ground cone, the 128-beam Velodyne of Boreas-RT the same drift, and each of the six scan-to-map pipelines we tested, including two designed against vertical drift, converts the offset into a pitch error that grows with distance, about $2.6\dgr$ per kilometre for each $0.1\dgr$ of offset in KISS-ICP on KITTI.
LEVEL corrects the offset at the input of an unmodified odometry.
Where enough lasers with small individual errors reach the ground within a few tens of metres, the offset can be measured without any reference from the shape of the ground in the scans; for a given odometry it is refined with two runs on one reference sequence.
With host values calibrated on one sequence per sensor, the mean absolute pitch drift of KISS-ICP and GenZ-ICP fell from more than 3\,\dpk{} to less than 0.4\,\dpk{} on KITTI and Odyssey, and the aligned height error on a Boreas-RT test drive by factors of \borKissTestZRatio{} and \borGenzTestZRatio.
The remaining route-dependent variation of the drift-zero, about $0.01\dgr$, marks the limit of a constant correction.


\begin{thebibliography}{10}
\providecommand{\url}[1]{#1}

\bibitem{zhang2014loam}
J.~Zhang and S.~Singh, ``{LOAM}: Lidar odometry and mapping in real-time,'' in \emph{Proc. Robot.: Sci. Syst. (RSS)}, Berkeley, CA, USA, Jul. 2014.

\bibitem{deschaud2018imls}
J.-E. Deschaud, ``{IMLS-SLAM}: Scan-to-model matching based on {3D} data,'' in \emph{Proc. IEEE Int. Conf. Robot. Autom. (ICRA)}, Brisbane, QLD, Australia, May 2018, pp. 2480--2485.

\bibitem{dellenbach2022ct}
P.~Dellenbach, J.-E. Deschaud, B.~Jacquet, and F.~Goulette, ``{CT-ICP}: Real-time elastic {LiDAR} odometry with loop closure,'' in \emph{Proc. IEEE Int. Conf. Robot. Autom. (ICRA)}, Philadelphia, PA, USA, May 2022, pp. 5580--5586.

\bibitem{vizzo2023kiss}
I.~Vizzo, T.~Guadagnino, B.~Mersch, L.~Wiesmann, J.~Behley, and C.~Stachniss, ``{KISS-ICP}: In defense of point-to-point {ICP} -- Simple, accurate, and robust registration if done the right way,'' \emph{IEEE Robot. Autom. Lett.}, vol.~8, no.~2, pp. 1029--1036, Feb. 2023.

\bibitem{lee2025genz}
D.~Lee, H.~Lim, and S.~Han, ``{GenZ-ICP}: Generalizable and degeneracy-robust {LiDAR} odometry using an adaptive weighting,'' \emph{IEEE Robot. Autom. Lett.}, vol.~10, no.~1, pp. 152--159, Jan. 2025.

\bibitem{zheng2024trajlo}
X.~Zheng and J.~Zhu, ``{Traj-LO}: In defense of {LiDAR}-only odometry using an effective continuous-time trajectory,'' \emph{IEEE Robot. Autom. Lett.}, vol.~9, no.~2, pp. 1961--1968, Feb. 2024.

\bibitem{ferrari2024mad}
S.~Ferrari, L.~Di~Giammarino, L.~Brizi, and G.~Grisetti, ``{MAD-ICP}: It is all about matching data -- Robust and informed {LiDAR} odometry,'' \emph{IEEE Robot. Autom. Lett.}, vol.~9, no.~11, pp. 9175--9182, Nov. 2024.

\bibitem{shan2018lego}
T.~Shan and B.~Englot, ``{LeGO-LOAM}: Lightweight and ground-optimized lidar odometry and mapping on variable terrain,'' in \emph{Proc. IEEE/RSJ Int. Conf. Intell. Robots Syst. (IROS)}, Madrid, Spain, Oct. 2018, pp. 4758--4765.

\bibitem{koide2019portable}
K.~Koide, J.~Miura, and E.~Menegatti, ``A portable three-dimensional {LIDAR}-based system for long-term and wide-area people behavior measurement,'' \emph{Int. J. Adv. Robot. Syst.}, vol.~16, no.~2, 2019, Art. no. 1729881419841532.

\bibitem{wei2021groundslam}
X.~Wei, J.~Lv, J.~Sun, and S.~Pu, ``{Ground-SLAM}: Ground constrained {LiDAR} {SLAM} for structured multi-floor environments,'' 2021, \emph{arXiv:2103.03713}.

\bibitem{shan2020liosam}
T.~Shan, B.~Englot, D.~Meyers, W.~Wang, C.~Ratti, and D.~Rus, ``{LIO-SAM}: Tightly-coupled lidar inertial odometry via smoothing and mapping,'' in \emph{Proc. IEEE/RSJ Int. Conf. Intell. Robots Syst. (IROS)}, Las Vegas, NV, USA, Oct. 2020, pp. 5135--5142.

\bibitem{xu2022fastlio2}
W.~Xu, Y.~Cai, D.~He, J.~Lin, and F.~Zhang, ``{FAST-LIO2}: Fast direct {LiDAR}-inertial odometry,'' \emph{IEEE Trans. Robot.}, vol.~38, no.~4, pp. 2053--2073, Aug. 2022.

\bibitem{geiger2012kitti}
A.~Geiger, P.~Lenz, and R.~Urtasun, ``Are we ready for autonomous driving? {The} {KITTI} vision benchmark suite,'' in \emph{Proc. IEEE Conf. Comput. Vis. Pattern Recognit. (CVPR)}, Providence, RI, USA, Jun. 2012, pp. 3354--3361.

\bibitem{zheng2021elo}
X.~Zheng and J.~Zhu, ``Efficient {LiDAR} odometry for autonomous driving,'' \emph{IEEE Robot. Autom. Lett.}, vol.~6, no.~4, pp. 8458--8465, Oct. 2021.

\bibitem{odyssey}
A.~Kurda, S.~Steuernagel, L.~Jung, and M.~Baum, ``Odyssey: An automotive lidar-inertial odometry dataset with {GNSS}-denied situations,'' \emph{Int. J. Robot. Res.}, 2026, early access, doi: 10.1177/02783649261495584.

\bibitem{lisus2026boreasrt}
D.~Lisus, K.~M. Papais, C.~Le~Gentil, E.~Preston-Krebs, A.~Lambert, K.~Y.~K. Leung, and T.~D. Barfoot, ``Boreas Road Trip: A multi-sensor autonomous driving dataset on challenging roads,'' \emph{Int. J. Robot. Res.}, 2026, early access, doi: 10.1177/02783649261479362.

\bibitem{glennie2010static}
C.~Glennie and D.~D. Lichti, ``Static calibration and analysis of the {Velodyne} {HDL-64E} {S2} for high accuracy mobile scanning,'' \emph{Remote Sens.}, vol.~2, no.~6, pp. 1610--1624, Jun. 2010.

\bibitem{gordon2013calibration}
M.~Gordon and J.~Meidow, ``Calibration of a multi-beam laser system by using a {TLS}-generated reference,'' \emph{ISPRS Ann. Photogramm. Remote Sens. Spatial Inf. Sci.}, vol. II-5/W2, pp. 85--90, 2013.

\bibitem{glennie2016vlp16}
C.~L. Glennie, A.~Kusari, and A.~Facchin, ``Calibration and stability analysis of the {VLP-16} laser scanner,'' \emph{Int. Arch. Photogramm. Remote Sens. Spatial Inf. Sci.}, vol. XL-3/W4, pp. 55--60, 2016.

\bibitem{levinson2010unsupervised}
J.~Levinson and S.~Thrun, ``Unsupervised calibration for multi-beam lasers,'' in \emph{Experimental Robotics: The 12th International Symposium on Experimental Robotics}, O.~Khatib, V.~Kumar, and G.~Sukhatme, Eds. Berlin, Germany: Springer, 2014, pp. 179--193.

\bibitem{nouira2016point}
H.~Nouira, J.~E. Deschaud, and F.~Goulette, ``Point cloud refinement with a target-free intrinsic calibration of a mobile multi-beam {LIDAR} system,'' \emph{Int. Arch. Photogramm. Remote Sens. Spatial Inf. Sci.}, vol. XLI-B3, pp. 359--366, 2016.

\bibitem{lv2022oalicalib}
J.~Lv, X.~Zuo, K.~Hu, J.~Xu, G.~Huang, and Y.~Liu, ``Observability-aware intrinsic and extrinsic calibration of {LiDAR-IMU} systems,'' \emph{IEEE Trans. Robot.}, vol.~38, no.~6, pp. 3734--3753, Dec. 2022.

\bibitem{zhang2021intrinsic}
X.~Zhang, K.~Jiang, K.~Sun, M.~Liu, Z.~Shao, P.~Xiao, and D.~Yang, ``Intrinsic parameters modeling for {LiDAR} and point cloud correction method,'' \emph{Automot. Eng.}, vol.~43, no.~8, pp. 1228--1237, 2021 (in Chinese).

\bibitem{laconte2019lidar}
J.~Laconte, S.-P. Desch\^enes, M.~Labussi\`ere, and F.~Pomerleau, ``Lidar measurement bias estimation via return waveform modelling in a context of {3D} mapping,'' in \emph{Proc. IEEE Int. Conf. Robot. Autom. (ICRA)}, Montreal, QC, Canada, May 2019, pp. 8100--8106.

\bibitem{rott2022alignment}
A.~Rott, J.~Schneemann, F.~Theuer, J.~J. Trujillo~Quintero, and M.~K\"uhn, ``Alignment of scanning lidars in offshore wind farms,'' \emph{Wind Energy Sci.}, vol.~7, no.~1, pp. 283--297, 2022.

\bibitem{gramitzky2026ssl}
K.~Gramitzky, F.~J\"ager, D.~Callies, T.~Hildebrand, J.~K. Lundquist, and L.~Pauscher, ``Alignment of scanning lidars in offshore campaigns -- an extension of the sea surface levelling method,'' \emph{Wind Energy Sci.}, vol.~11, no.~3, pp. 861--882, 2026.

\bibitem{galeote2023gndlo}
A.~Galeote-Luque, J.-R. Ruiz-Sarmiento, and J.~Gonzalez-Jimenez, ``{GND-LO}: Ground decoupled {3D} lidar odometry based on planar patches,'' \emph{IEEE Robot. Autom. Lett.}, vol.~8, no.~11, pp. 6923--6930, Nov. 2023.

\bibitem{pan2021mulls}
Y.~Pan, P.~Xiao, Y.~He, Z.~Shao, and Z.~Li, ``{MULLS}: Versatile {LiDAR} {SLAM} via multi-metric linear least square,'' in \emph{Proc. IEEE Int. Conf. Robot. Autom. (ICRA)}, Xi'an, China, May 2021, pp. 11633--11640.

\bibitem{wang2025rolo}
Y.~Wang, B.~Ren, X.~Zhang, P.~Wang, C.~Wang, R.~Song, Y.~Li, and M.~Q.-H. Meng, ``{ROLO-SLAM}: Rotation-optimized {LiDAR}-only {SLAM} in uneven terrain with ground vehicle,'' \emph{J. Field Robot.}, vol.~42, no.~3, pp. 880--902, May 2025.

\bibitem{huber1964robust}
P.~J. Huber, ``Robust estimation of a location parameter,'' \emph{Ann. Math. Statist.}, vol.~35, no.~1, pp. 73--101, Mar. 1964.

\bibitem{burnett2023boreas}
K.~Burnett, D.~J. Yoon, Y.~Wu, A.~Z. Li, H.~Zhang, S.~Lu, J.~Qian, W.-K. Tseng, A.~Lambert, K.~Y.~K. Leung, A.~P. Schoellig, and T.~D. Barfoot, ``Boreas: A multi-season autonomous driving dataset,'' \emph{Int. J. Robot. Res.}, vol.~42, no.~1--2, pp. 33--42, 2023.

\bibitem{sturm2012benchmark}
J.~Sturm, N.~Engelhard, F.~Endres, W.~Burgard, and D.~Cremers, ``A benchmark for the evaluation of {RGB-D} {SLAM} systems,'' in \emph{Proc. IEEE/RSJ Int. Conf. Intell. Robots Syst. (IROS)}, Vilamoura-Algarve, Portugal, Oct. 2012, pp. 573--580.

\bibitem{umeyama1991least}
S.~Umeyama, ``Least-squares estimation of transformation parameters between two point patterns,'' \emph{IEEE Trans. Pattern Anal. Mach. Intell.}, vol.~13, no.~4, pp. 376--380, Apr. 1991.

\bibitem{zhang2018tutorial}
Z.~Zhang and D.~Scaramuzza, ``A tutorial on quantitative trajectory evaluation for visual(-inertial) odometry,'' in \emph{Proc. IEEE/RSJ Int. Conf. Intell. Robots Syst. (IROS)}, Madrid, Spain, Oct. 2018, pp. 7244--7251.

\end{thebibliography}
\end{document}